\pdfoutput=1
\documentclass[preprint,times,11pt,number,sort&compress]{elsarticle}

\usepackage[a4paper,margin=2.0cm]{geometry}
\usepackage{amsmath,amssymb,amsthm,mathtools,bm}
\usepackage{booktabs,multirow}
\usepackage[table]{xcolor}
\usepackage{graphicx}
\usepackage{algorithm}
\usepackage{algpseudocode}
\usepackage{enumitem}
\usepackage{microtype}
\usepackage{placeins}
\usepackage[colorlinks=true,linkcolor=prblue,citecolor=prblue,urlcolor=prblue]{hyperref}
\definecolor{prblue}{HTML}{1B4F72}
\definecolor{oursblue}{HTML}{EBF3FA}
\definecolor{oursteal}{HTML}{E6F4F1}
\definecolor{violred}{HTML}{C0392B}

\makeatletter
\def\ps@pprintTitle{%
  \let\@oddhead\@empty
  \let\@evenhead\@empty
  \def\@oddfoot{\footnotesize\itshape Preprint.\hfill}%
  \let\@evenfoot\@oddfoot
}
\makeatother

\setlist{nosep,topsep=3pt,partopsep=0pt,itemsep=2pt,leftmargin=*}
\AtBeginDocument{%
  \setlength{\abovedisplayskip}{6pt plus 2pt minus 2pt}%
  \setlength{\belowdisplayskip}{6pt plus 2pt minus 2pt}%
  \setlength{\abovedisplayshortskip}{4pt plus 1pt minus 1pt}%
  \setlength{\belowdisplayshortskip}{4pt plus 1pt minus 1pt}%
}

\newtheorem{theorem}{Theorem}

\newcommand{\E}{\mathbb{E}}
\newcommand{\Prob}{\mathbb{P}}
\newcommand{\Ind}{\mathbb{I}}
\newcommand{\Rmiss}{R_{\mathrm{miss}}}
\newcommand{\Rret}{R_{\mathrm{ret}}}
\newcommand{\Cset}{\widehat{C}}

\begin{document}

\begin{frontmatter}

\title{\textsc{TriCal}: Joint Risk-Controlled Calibration of Sampling and Prediction Sets for Open-Ended Language Generation}

\author[inst1]{Zijun Jia}
\author[inst2]{Yiyao Qian}
\author[inst3]{Tianyi Zhou}

\author[inst1]{Diyin Tang}
\author[inst1]{Jinsong Yu\corref{cor1}}
\ead{yujs@buaa.edu.cn}
\author[inst3]{Zhiyuan Wang\corref{cor1}}
\ead{yhzywang@gmail.com}

\cortext[cor1]{Corresponding authors.}

\affiliation[inst1]{
    organization={Beihang University},
    city={Beijing},
    country={China}
}
\affiliation[inst2]{
    organization={University of Electronic Science and Technology of China},
    city={Chengdu},
    country={China}
}
\affiliation[inst3]{
    organization={City University of Hong Kong},
    city={Hong Kong SAR},
    country={China}
}

\begin{abstract}
Conformal prediction provides distribution-free risk control for open-ended large language model (LLM) generation, yet constructing a reliable prediction set depends on both how many candidate answers are sampled and how those candidates are pruned.
Existing conformal wrappers either fix the sampling budget at a large constant, such as twenty generations per query, and calibrate a single output threshold, or decouple sampling and filtering across separate risk budgets over unclustered raw generations without joint cost optimization or an end-to-end PAC guarantee.
Fixed-budget wrappers waste sampling compute and induce tail-cluster inflation that can enlarge prediction sets at high budgets.
Bringing the sampling budget inside clustered calibration resolves this bottleneck, yet it breaks classical monotone risk control.
We jointly calibrate the sampling budget and a continuous cluster-support threshold, making the compute resource to be minimized an explicit coordinate of the calibration grid.
Across eight open-weight LLMs on TriviaQA and CoQA under two automatic admissibility oracles, the grid reveals asymmetric monotonicity: miscoverage risk is weakly monotone in the support threshold at any fixed budget, whereas increasing the budget induces frequent pointwise non-monotonic flips.
We introduce \textsc{TriCal}, a dual-track framework that optimizes a configurable compute-and-size cost under a single target risk level $\alpha$.
\textsc{TriCal-CRC} adapts non-monotone stability-based risk control for empirical marginal risk, while \textsc{TriCal-LTT} applies a zero-split uniform exact Bretz graphical test for end-to-end finite-sample PAC certification with explicit abstention.
Across 200 calibration--test splits, \textsc{TriCal} meets target set miscoverage while sharply reducing generations per query, avoiding unclustered set bloat, and improving PAC deployment and co-deployed efficiency over native baselines.
\end{abstract}


\end{frontmatter}

\section{Introduction}
\label{sec:intro}

Open-ended question answering with large language models (LLMs) requires reliable uncertainty quantification to bound set-level miscoverage~\cite{kuhn2023semantic,farquhar2024detecting,duan2024shifting,lin2024generating,wang2025wse}. Conformal prediction~\cite{vovk2005algorithmic,angelopoulos2023conformal} and conformal risk control~\cite{bates2021distribution,angelopoulos2024conformal} wrap a black-box LLM in a prediction set designed to contain at least one acceptable answer under a user-specified risk level $\alpha$. Unlike finite-label classification, however, open-ended generation cannot enumerate the text space. Instead, a conformal wrapper must draw $M$ candidate generations per query from the LLM, merge semantically equivalent candidates into clusters, and filter those clusters to form the final prediction set~\cite{quach2024conformal,wang2024conu,hu2026mird}.

Existing black-box conformal wrappers address sampling and filtering in three distinct ways, each leaving a structural gap. Fixed-budget methods such as \textsc{ConU}~\cite{wang2024conu} and \textsc{MiRD}~\cite{hu2026mird} fix $M{=}20$ generations per query and calibrate only a one-dimensional (1D) output threshold. Always drawing twenty generations wastes 55\%--90\% of sampling compute on confident models where $M{\in}[2,9]$ already satisfies the risk target. Excess sampling also triggers \emph{tail-cluster inflation}, where additional draws spawn spurious low-frequency clusters so that fixed $M{=}20$ produces \emph{larger} prediction sets than a smaller calibrated budget even after optimal threshold pruning (Fig.~\ref{fig:decomp}b). Moreover, because \textsc{ConU} and \textsc{MiRD} lack an abstention gate (\texttt{NO-DEPLOY}) that refuses to deploy a policy when no candidate meets the risk target, their test risk exceeds $\alpha$ whenever irreducible sampling miss or post-clustering representative drift surpasses $\alpha$.

Two recent lines of work relax a fixed sampling budget, yet both incur complementary trade-offs. In a decoupled two-stage design, \textsc{SAFER}~\cite{wang2026safer} first uses Clopper--Pearson upper bounds to choose the smallest raw sampling budget $\hat{s} \le M_{\max}$ that meets a Stage-I risk budget $\alpha_1$ (abstaining if none suffices), and then applies conditional conformal risk control (CRC) to filter those $\hat{s}$ candidates under a separate risk budget $\beta_f$. Because \textsc{SAFER} splits $\alpha$ manually into $(\alpha_1, \beta_f)$ without joint cost optimization, relies on unclustered raw generations to preserve Stage-I monotonicity (retaining duplicate sentences in the output set), and combines a Stage-I high-probability bound with a Stage-II \emph{marginal} expectation bound, it does not guarantee end-to-end PAC risk control on the deployed policy (Section~\ref{sec:method}, \ref{app:safer}). Alternatively, \textsc{CLM}~\cite{quach2024conformal} calibrates sequential stopping via Learn-then-Test (LTT)~\cite{angelopoulos2025learn}, yet its 20/80 calibration split and greedy first-seen filtering reduce deployment rates and enforce serial decoding.

\begin{figure}[!tbp]
    \centering
    \includegraphics[width=0.98\textwidth]{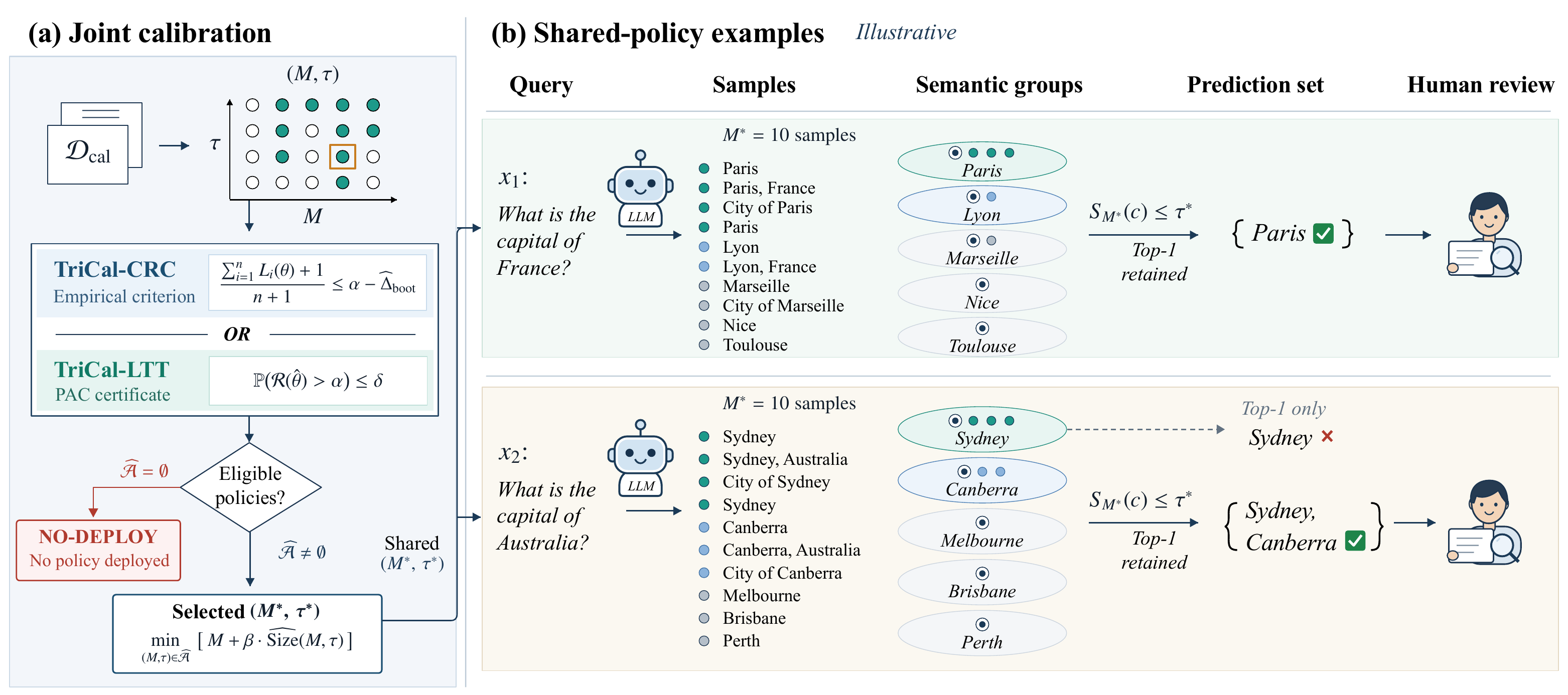}
    \caption{\textbf{Overview of the \textsc{TriCal} framework.} \textbf{(a) Joint calibration:} Given a calibration set $\mathcal{D}_{\mathrm{cal}}$ and a 2D policy grid $(M,\tau)$, practitioners run either \textsc{TriCal-CRC} (empirical stability criterion) or \textsc{TriCal-LTT} (zero-split exact Bretz PAC certificate) to identify eligible policies $\widehat{\mathcal{A}}$, abstaining via \texttt{NO-DEPLOY} when $\widehat{\mathcal{A}}{=}\emptyset$ and otherwise selecting the joint-cost optimum $(M^*,\tau^*)$. \textbf{(b) Shared-policy examples (illustrative):} At test time, every query uses the same calibrated policy $(M^*,\tau^*)$. Confident queries (e.g., $x_1$) retain only the Top-1 medoid (\texttt{Paris}), while uncertain queries ($x_2$) also retain secondary high-support clusters (\texttt{Canberra}) so the prediction set recovers the ground-truth answer missed by Top-1 alone.}
    \label{fig:framework}
\end{figure}

We formulate \textbf{joint two-dimensional (2D) calibration} over a policy pair $(M, \tau)$ consisting of the batch sampling budget $M$ and a continuous cluster-support pruning threshold $\tau$, forming a coupled grid $\Lambda = \{1,\dots,M_{\max}\} \times \mathcal{T}$ in which the compute budget to be minimized is itself a calibrated coordinate. Bringing $M$ inside $\Lambda$ exposes an \emph{asymmetric monotonicity} structure across the two axes. At any fixed $M$, tightening $\tau$ shrinks the prediction set and makes miscoverage loss \emph{weakly monotone}. At any fixed $\tau$, however, adding another generation can replace a cluster's chosen medoid representative or dilute a cluster's relative support score, causing pointwise $0{\to}1$ loss flips on 3.1\%--9.8\% of queries on average and up to 15.8\% on individual models (Appendix Tables~\ref{tab:app_tqa_sim}--\ref{tab:app_coqa_ent}). Classical monotone conformal risk control~\cite{angelopoulos2024conformal} therefore cannot be applied directly along $M$.

To calibrate policies on this non-monotone grid without splitting away calibration data or separating risk budgets, we propose \textbf{\textsc{TriCal}} (Fig.~\ref{fig:framework}), a unified dual-track framework that minimizes a configurable compute-and-size cost $J_\beta(M, \tau) = M + \beta\,\mathrm{Size}(M, \tau)$ (where $\beta \ge 0$ weights set size against generations per query) over one shared parallel batch-sampling pipeline:
\begin{itemize}
    \item \textbf{Track A (\textsc{TriCal-CRC}, Empirical Marginal Control):} Adapts non-monotone conformal risk control \mbox{(\textsc{CRC-C})}~\cite{angelopoulos2026nonmonotonic} to the symmetric 2D joint-cost minimizer, pairing its exact population stability condition (Theorem~\ref{thm:crcc}) with bootstrap stability estimation without sample splitting.
    \item \textbf{Track B (\textsc{TriCal-LTT}, Finite-Sample PAC Control):} Exploits the asymmetric structure of $\Lambda$ via a zero-split, fully symmetric \emph{Uniform Exact Bretz Graphical Test}~\cite{bretz2009graphical} that routes and recycles the error budget $\delta$ across the grid. Because the closed test controls the strong family-wise error rate ($\mathrm{FWER} \le \delta$) simultaneously over all certified policies, minimizing $J_\beta$ over the certified set yields an exact finite-sample PAC guarantee (Theorem~\ref{thm:ltt}) with explicit \texttt{NO-DEPLOY} abstention.
\end{itemize}

Across 8 open-weight LLMs (14 model--dataset pairs) spanning two English QA benchmarks under two automatic admissibility oracles (\textsc{TriviaQA-Sim/Ent} and \textsc{CoQA-Sim/Ent}, two $\alpha$ tiers each, 200 splits), our work makes three main contributions:
\begin{enumerate}
    \item \textbf{Problem Formulation and Structural Diagnosis:} We bring sampling budget $M$ into conformal calibration, diagnosing fixed-$M{=}20$ tail-cluster inflation and asymmetric 2D loss monotonicity.
    \item \textbf{Unified Dual-Track Calibration:} \textsc{TriCal-CRC} empirically keeps both marginal and deployed-conditional risk at or below $\alpha$ across all 8 settings, whereas \textsc{ConU} and \textsc{MiRD} violate 6 and 4 settings respectively. \textsc{TriCal-LTT} delivers an end-to-end finite-sample PAC certificate without calibration splitting, maintaining worst-model empirical finite-pool exceedance at or below $0.5\%$ everywhere.
    \item \textbf{Compute Savings and Clear 1D/2D Dissection:} Against native uncapped baselines, \textsc{TriCal-CRC} cuts generations per query by 56\%--90\% and joint cost $J_8$ by 37\%--62\% relative to \textsc{MiRD}. Under PAC certification, \textsc{TriCal-LTT} raises deployment by up to $+25.4$~pp ($2.1\times$) over \textsc{CLM} while reducing co-deployed generations by 55\%--80\%, set size by 7\%--17\%, and $J_8$ by 30\%--49\%. Compared against verbatim two-stage \textsc{SAFER}, \textsc{TriCal-LTT} reduces co-deployed $J_8$ by 47\%--64\% under a sampling-heavy budget split and by 78\%--90\% under a balanced split. Dissecting the two grid axes further shows that calibrating $M$ (including our 1D budget-only specialization that retains all clusters) drives the primary savings over fixed $M{=}20$, while jointly calibrating $\tau$ yields strict size and $J_8$ gains on Track~A and flexible $\beta$-adaptive set compression across $\beta \in [0, 100]$ on both tracks.
\end{enumerate}

\section{Related Work}
\label{sec:related}

\paragraph{Conformal Prediction for Open-Ended LLMs}
Adapting split conformal prediction~\cite{papadopoulos2002inductive,romano2020classification} and risk-controlling prediction sets~\cite{bates2021distribution} to free-form text faces unbounded output spaces and finite sampling error. Beyond black-box uncertainty estimation via semantic similarity or relevance-weighted entropy~\cite{kuhn2023semantic,duan2024shifting,lin2024generating,wang2025wse}, early conformal wrappers such as \textsc{ConU}~\cite{wang2024conu}, \textsc{SConU}~\cite{wang2025sconu}, and logit-free API calibration~\cite{su2024api} either condition calibration on sampling success or fix the candidate pool, leaving end-to-end risk uncalibrated whenever all $M$ draws miss. \textsc{MiRD}~\cite{hu2026mird} introduces greedy semantic clustering ($0.60$ threshold) at fixed $M{=}20$, bounding risk only up to $\alpha$ plus the irreducible sampling-miss rate at $M{=}20$ rather than enforcing end-to-end risk $\le \alpha$. To avoid a fixed budget, \textsc{SAFER}~\cite{wang2026safer} adopts a two-stage pipeline in which Stage~I calibrates a minimal sampling budget $\hat{s} \le M_{\max}$ on unclustered generations via Clopper--Pearson upper bounds (with abstention when unattainable) and Stage~II applies conditional CRC filtering over covered calibration queries under a separate risk budget $\beta_f$. As we analyze in Section~\ref{sec:method} and \ref{app:safer}, however, \textsc{SAFER}'s manual budget split, unclustered outputs, and mixing of a Stage-I PAC bound with a Stage-II marginal CRC bound leave substantial efficiency and theoretical gaps. In a sequential regime, \textsc{CLM}~\cite{quach2024conformal} adapts Pareto testing~\cite{laufer2023efficiently} to calibrate stopping and filtering via 20/80 split LTT. Parallel lines of work investigate conformal abstention and selective prediction for LLMs---including \textsc{COIN}~\cite{wang2026coin}, conformal abstention~\cite{yadkori2024mitigating}, linear expectation constraints (\textsc{LEC})~\cite{wang2026lec}, and conditional or hierarchical text guarantees~\cite{cherian2024large,mohri2024language}---while related uncertainty-adaptive and risk-controlled conformal frameworks have also been deployed in safety-critical pattern recognition domains such as speech emotion recognition~\cite{jia2025coverage}, fault detection~\cite{mei2025calibrated}, and 3D medical lesion segmentation~\cite{tan2026conformal}. Unlike fixed-$M$ wrappers and two-stage raw-generation pipelines, \textsc{TriCal} jointly optimizes $(M,\tau)$ over semantically clustered medoids under a single risk target $\alpha$. Unlike \textsc{CLM}, \textsc{TriCal-LTT} avoids calibration splitting through exact graphical multiple testing.

\paragraph{Non-Monotone Risk Control, LTT, and Sampling-Budget Trade-offs}
Classical Conformal Risk Control (CRC)~\cite{angelopoulos2024conformal} relies on 1D monotone losses. Recent extensions handle non-monotone multi-dimensional losses through algorithmic leave-one-out stability (\textsc{CRC-C})~\cite{angelopoulos2026nonmonotonic}, grid discretization~\cite{aldirawi2026conformal}, and stability-compensated threshold calibration for selection-conditioned LLM risk control~\cite{wang2026sclec}. When finite-sample PAC control is required without monotonicity, Learn-then-Test (LTT)~\cite{angelopoulos2025learn} recasts calibration as multiple hypothesis testing, and graphical testing~\cite{bretz2009graphical} supplies zero-split, order-invariant FWER control with dynamic weight recycling. Recently, \textsc{BalanceRAG}~\cite{jia2026balancerag} applied sequential graphical testing over a 2D threshold lattice to jointly calibrate cascaded retrieval-augmented generation. Separately, adaptive-consistency methods reduce repeated LLM sampling heuristically without finite-sample coverage guarantees~\cite{aggarwal2023lets}, whereas Backward Conformal Prediction (BCP)~\cite{gauthier2025backward,gauthier2025evalues} studies the complementary fixed-compute regime in which prediction set size is hard-capped at $K$ and miscoverage risk floats via e-values. \textsc{TriCal} instead locks target miscoverage risk at or below $\alpha$ while jointly calibrating the sampling budget $M$ and cluster-support threshold $\tau$ on a coupled 2D grid.

\section{Problem Setup and 2D Grid Structure}
\label{sec:problem}

\subsection{Shared Inference and Continuous Support Scoring}
At test time, our inference pipeline maps an input prompt $x$ to a concise prediction set in four deterministic steps: drawing a batch of candidate answers from a black-box LLM, grouping semantically equivalent candidates into clusters, picking one representative per cluster, and retaining clusters whose support clears a threshold. Specifically, given a sampling budget $M \in \{1,\dots,M_{\max}\}$, the wrapper draws $M$ i.i.d.\ candidate generations $\mathcal{G}_M(x) = \{G_1,\dots,G_M\}$ in a single parallel batch call (we set $M_{\max}{=}20$ in our experiments to match prior benchmarks~\cite{hu2026mird}). It then computes a pairwise semantic similarity matrix $\mathrm{sim}(G_a, G_b)$ over $\mathcal{G}_M(x)$ and partitions the generations into semantic clusters $\{c_1,\dots,c_{n_c}\}$. While our calibration guarantees hold for any fixed deterministic clustering rule, our experiments follow \textsc{MiRD}~\cite{hu2026mird} verbatim and use greedy clustering at similarity threshold $0.60$.

\begin{figure}[!tbp]
    \centering
    \includegraphics[width=0.96\textwidth]{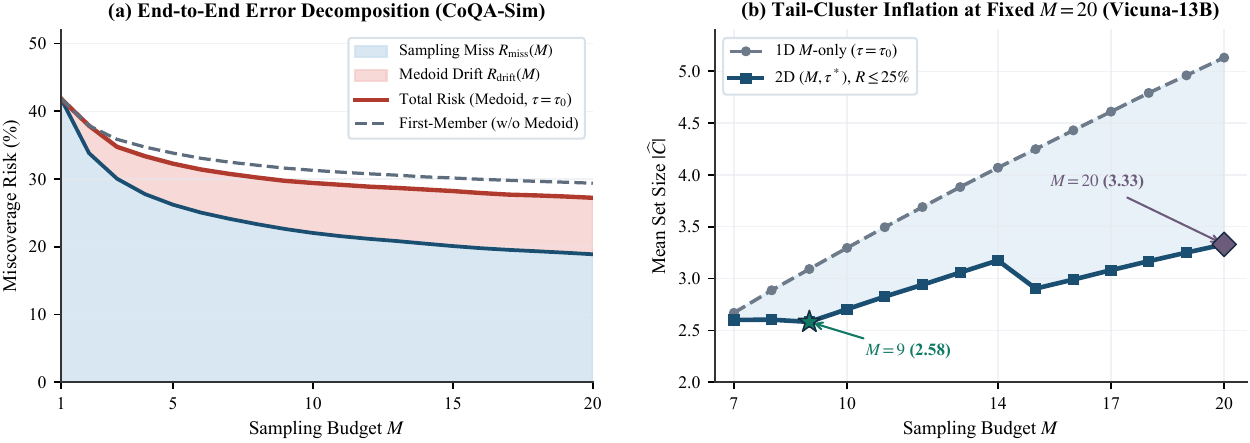}
    \caption{\textbf{Empirical diagnostics motivating joint 2D $(M,\tau)$ calibration.} \textbf{(a) End-to-end error decomposition on CoQA-Sim (6-model mean):} Total uncapped risk ($\tau{=}\tau_0$) decomposes into irreducible Sampling Miss $\Rmiss(M)$ and intra-cluster Medoid Drift; selecting cluster medoids lowers error over first-member representatives across all $M$. \textbf{(b) Tail-cluster inflation on Vicuna-13B (CoQA-Sim, $\alpha{=}25\%$):} Fixed $M{=}20$ yields larger sets ($3.33$) even after optimal $\tau$-pruning than jointly calibrated $M{=}9$ ($2.58$, $-55\%$ generations).}
    \label{fig:decomp}
\end{figure}

Each cluster must be reduced to a single answer string before presentation. Picking the first-arriving sample introduces unnecessary variance when an early draw is noisy, so we select each cluster's intra-cluster \emph{medoid} without requiring labels:
\begin{equation}
\label{eq:medoid}
y_{\mathrm{rep}}(c) = \arg\max_{k \in c} \frac{1}{|c|}\sum_{j \in c}\mathrm{sim}(G_k, G_j).
\end{equation}
Replacing first-member selection with Eq.~\eqref{eq:medoid} consistently lowers miscoverage by 1.0--6.4~pp across sampling budgets (Fig.~\ref{fig:decomp}a). To filter out low-support clusters, we also need a nonconformity score that remains informative at small $M$. \textsc{MiRD}'s discrete frequency score $1 - |c|/M$ collapses onto coarse ties when $M$ is small (for example, all singleton clusters tie at $0.75$ when $M{=}4$), leaving threshold pruning almost no resolution. Using the same similarity matrix, we define a continuous nonconformity score
\begin{equation}
\label{eq:smooth_score}
S_M(c) = 1 - \frac{1}{M}\sum_{k=1}^{M}\max\!\big(0,\, \mathrm{sim}(y_{\mathrm{rep}}(c), G_k)\big) \in [0, 1],
\end{equation}
assigning lower nonconformity to representatives well supported across the batch.

We rank the clusters by descending cluster count $|c|$ (breaking ties by ascending $S_M(c)$) as $c_{(1)}, \dots, c_{(n_c)}$. A \emph{policy} $\theta = (M, \tau)$ pairs a batch budget $M$ with a support threshold $\tau$ chosen from a finite 2D grid $\Lambda = \{1,\dots,M_{\max}\} \times \mathcal{T}$, and applies that shared pair to every test prompt. Given $(M, \tau) \in \Lambda$, the uncapped, non-empty prediction set retains the top-ranked cluster medoid together with every secondary cluster clearing $\tau$:
\begin{equation}
\label{eq:pred_set}
\Cset_{M,\tau}(x) = \{y_{\mathrm{rep}}(c_{(1)})\} \;\cup\; \big\{y_{\mathrm{rep}}(c_{(r)}) : r \ge 2,\; S_M(c_{(r)}) \le \tau\big\}.
\end{equation}
Retaining $y_{\mathrm{rep}}(c_{(1)})$ guarantees a non-empty prediction set for every query. The statistical framework in Section~\ref{sec:method} accepts any finite threshold grid $\mathcal{T}$ chosen before seeing calibration labels. In our experiments, we instantiate $\mathcal{T}$ as a fixed 16-level grid $\mathcal{T} = \{1.01, 0.80, 0.75, \dots, 0.20, 0.10, 0.00\}$, where $\tau_0{=}1.01$ retains all semantic clusters (no pruning) and $\tau_{15}{=}0.00$ collapses $\Cset_{M,\tau}(x)$ to the Top-1 medoid ($|\Cset|{=}1$).

\subsection{Risk Decomposition, Joint Cost, and Asymmetric Monotonicity}
To evaluate whether a prediction set covers a valid answer, let $A(x, y) \in \{0, 1\}$ denote an admissibility oracle (instantiated in our experiments as embedding similarity $\ge 0.60$ or bidirectional NLI entailment to the reference answer). A query $x_i$ incurs miscoverage loss $L_i(M, \tau) = \Ind[\forall y \in \Cset_{M,\tau}(x_i),\, A(x_i, y){=}0] \in \{0,1\}$ whenever none of the returned representatives is admissible. On grouped benchmarks such as CoQA, where multiple dialogue turns share a single passage and are therefore correlated, we average loss and set size within each story $g$ to form story-level quantities $L_g(M,\tau) \in [0,1]$. Treating each story as one unit is required to preserve independence across calibration units under the assumptions of Section~\ref{sec:method}.

End-to-end expected risk splits into two physically distinct sources of error. A query suffers irreducible \emph{Sampling Miss} when all $M$ raw draws fail to contain any admissible answer, with rate $\Rmiss(M) = \E[\Ind[\forall k \le M,\, A(x, G_k){=}0]]$. The remaining \emph{Retention Loss}, $\Rret(M, \tau) = \E[L(M,\tau)] - \Rmiss(M)$, measures how often an admissible raw generation is lost either through intra-cluster medoid drift (already present at $\tau{=}\tau_0$) or through threshold pruning (at $\tau{<}\tau_0$). Balancing compute against output conciseness requires trading off the batch budget $M$ and the expected prediction set size, which we formalize with the linear joint cost
\begin{equation}
\label{eq:jcost}
J_\beta(M, \tau) = M + \beta\,\E\big[|\Cset_{M,\tau}(X)|\big], \qquad \beta \ge 0.
\end{equation}
Here $\beta$ is a user-chosen weight specifying how many LLM generations equal one extra cluster representative in the returned set. Our experiments use $\beta{=}8$ as the default in main tables and sweep $\beta \in [0, 100]$ to trace the full 2D compute--size trade-off.

Placing the sampling budget $M$ directly inside $\Lambda$ induces an \textbf{asymmetric monotonicity} structure across the two coordinates:
\begin{enumerate}
    \item \emph{Weak vertical monotonicity:} By construction of Eq.~\eqref{eq:pred_set}, tightening the threshold at any fixed $M$ nests the prediction sets ($\tau \le \tau' \implies \Cset_{M,\tau}(x_i) \subseteq \Cset_{M,\tau'}(x_i)$) and therefore guarantees $L_i(M,\tau) \ge L_i(M,\tau')$ pointwise for every query $i$, with equality at $M{=}1$ where only one cluster exists. This vertical property holds structurally for every dataset and model.
    \item \emph{Horizontal non-monotonicity:} At any fixed $\tau$, adding generation $G_{M+1}$ can shift a cluster's medoid from admissible to inadmissible or raise $S_{M+1}(c)$ above $\tau$. Empirically, this causes pointwise $0{\to}1$ loss flips on 3.1\%--9.8\% of queries on average across settings (3.1\% on TQA-Sim, 9.8\% on TQA-Ent and CoQA-Sim, and 9.6\% on CoQA-Ent, reaching up to 15.8\% on individual models; Appendix Tables~\ref{tab:app_tqa_sim}--\ref{tab:app_coqa_ent}). Because pointwise monotonicity fails along $M$, classical monotone CRC~\cite{angelopoulos2024conformal} is invalid on the horizontal axis.
\end{enumerate}

\section{Methodology: The \textsc{TriCal} Framework}
\label{sec:method}

A calibration procedure takes a calibration set $\mathcal{D}_{\mathrm{cal}} = \{Z_1,\dots,Z_n\}$ and outputs a deployed policy $\widehat{\theta} \in \Lambda \cup \{\texttt{NO-DEPLOY}\}$ for a new test unit $Z_{n+1}$. Our statistical guarantees require that calibration and test units be drawn i.i.d.\ (or exchangeably for Track~A) from the same population, corresponding to individual questions on TriviaQA and independent stories on CoQA. Returning \texttt{NO-DEPLOY} abstains from deploying a calibrated policy for that calibration split rather than refusing individual test queries, and contributes zero risk by convention. We target two complementary statistical regimes:
\begin{itemize}
    \item \textbf{Track A (Marginal Expected Risk):} $\E[L_{n+1}(\widehat{\theta})] \le \alpha$, with $L_{n+1}(\texttt{NO-DEPLOY}) := 0$.
    \item \textbf{Track B (Finite-Sample PAC):} $\Prob_{\mathcal{D}_{\mathrm{cal}}}(\mathcal{R}(\widehat{\theta}) > \alpha) \le \delta$, with $\mathcal{R}(\theta){=}\E[L_{n+1}(\theta)]$ and $\mathcal{R}(\texttt{NO-DEPLOY}){:=}0$.
\end{itemize}
Because these two guarantees serve distinct operational requirements, \textsc{TriCal-CRC} and \textsc{TriCal-LTT} are standalone instantiations rather than one predictor claiming both bounds simultaneously. Both tracks identify a set of eligible policies $\widehat{\mathcal{A}} \subseteq \Lambda$ (specialized to the certified set $\widehat{\Lambda}_{\mathrm{safe}}$ in Track~B) and minimize empirical joint cost over that set.

\paragraph{Why Mixed PAC--CRC Two-Stage Composition Fails End-to-End PAC Control}
Keeping marginal control (Track~A) separate from finite-sample PAC control (Track~B) is mathematically necessary because combining them across decoupled stages does not preserve a PAC certificate. Consider a two-stage pipeline such as \textsc{SAFER}~\cite{wang2026safer}. For a single calibrated policy $(\hat{s}, \hat{t})$ produced from $\mathcal{D}_{\mathrm{cal}}$, let $r = \Prob_{Z_{\mathrm{test}}}(\text{sampling miss at }\hat{s} \mid \mathcal{D}_{\mathrm{cal}})$ denote its conditional sampling failure rate and let $q = \Prob_{Z_{\mathrm{test}}}(\text{filtering miss at }\hat{t} \mid \text{sampling hit at }\hat{s},\, \mathcal{D}_{\mathrm{cal}})$ denote its conditional filtering failure rate. By the law of total probability, the deployed policy's exact test-time risk is
\begin{equation}
\label{eq:safer_comp}
R_{\mathrm{final}}(\hat{s}, \hat{t}) \;=\; r + (1 - r)\,q.
\end{equation}
If $r \le \alpha_1$ and $q \le \beta_f$ held simultaneously on the same calibration realization, Eq.~\eqref{eq:safer_comp} would indeed bound $R_{\mathrm{final}}$ by $\alpha_1 + (1{-}\alpha_1)\beta_f$. While Stage~I (Clopper--Pearson) guarantees the high-probability event $\Prob_{\mathcal{D}_{\mathrm{cal}}}(r \le \alpha_1) \ge 1{-}\delta$, however, Stage-II CRC bounds only the \emph{marginal expectation} $\E_{\mathcal{D}_{\mathrm{cal}}}[q] \le \beta_f$ across calibration draws and reuses the same $\mathcal{D}_{\mathrm{cal}}$ that selected $\hat{s}$. It does not control the high-probability event $\{q \le \beta_f\}$. When Stage~II uses a continuous nonconformity score, the conditional error $q$ fluctuates symmetrically around $\beta_f$ so that $\Prob_{\mathcal{D}_{\mathrm{cal}}}(q > \beta_f)$ approaches $50\%$. One can therefore construct cases where Stage~I holds with probability $1$ ($r \equiv \alpha_1$) and Stage-II CRC holds exactly ($\E[q] \le \beta_f$), yet $\Prob_{\mathcal{D}_{\mathrm{cal}}}(R_{\mathrm{final}} > \alpha_1 + (1{-}\alpha_1)\beta_f)$ approaches $50\% \gg \delta$ (formal counterexample in \ref{app:safer}, alongside empirical Stage-II exceedances up to $20.0\%$ in Section~\ref{sec:main_results}). \textsc{TriCal-LTT} avoids this composition gap by certifying the deployed 2D policy $(M^*, \tau^*)$ jointly under a single finite-sample PAC bound.

\subsection{Track A: 2D Joint-Cost \textup{\textsc{TriCal-CRC}}}
\label{sec:trical_crc}

Under Track~A, we want to pick the minimum-cost policy on $\Lambda$ whose empirical risk stays below a threshold while compensating for the non-monotonicity along $M$. For any risk threshold $t \in [0, 1]$ and dataset $\mathcal{D}$, let $\widehat{R}_{\mathcal{D}}(M,\tau)$ and $\widehat{\mathrm{Size}}_{\mathcal{D}}(M,\tau)$ denote the empirical mean miscoverage loss and empirical mean set size on $\mathcal{D}$. We define the permutation-invariant 2D joint-cost selector
\begin{equation}
\label{eq:crc_sel}
A_t(\mathcal{D}) = \arg\min_{(M,\tau)\in\Lambda:\,\widehat{R}_{\mathcal{D}}(M,\tau)\le t} \Big(M + \beta\,\widehat{\mathrm{Size}}_{\mathcal{D}}(M,\tau)\Big),
\end{equation}
which returns \texttt{NO-DEPLOY} whenever no policy satisfies $\widehat{R}_{\mathcal{D}}(M,\tau)\le t$. Exact cost ties are broken deterministically by smallest $M$ and then smallest $\tau$ (tightest pruning), a deterministic convention chosen in our implementation to preserve permutation invariance. Because $A_t$ is symmetric in $\mathcal{D}$ over the multi-dimensional space $\Lambda$, Theorem~1 of Angelopoulos~\cite{angelopoulos2026nonmonotonic} applies directly:

\begin{theorem}[Stability-Controlled 2D Risk Control~\cite{angelopoulos2026nonmonotonic}]
\label{thm:crcc}
Let $\mathcal{D}_{1:n+1}$ be exchangeable and let $A_t$ be any symmetric selector on $\Lambda$ with leave-one-out stability $\Delta(t)$ relative to reference $A_t^*(\mathcal{D}_{1:n+1})$:
\begin{equation}
\label{eq:stability}
\Delta(t) := \E\!\Bigg[\frac{1}{n+1}\sum_{i=1}^{n+1} \Big(L_i(A_t(\mathcal{D}_{-i})) - L_i(A_t^*(\mathcal{D}_{1:n+1}))\Big)\Bigg].
\end{equation}
If $\E[L_{n+1}(A_t^*(\mathcal{D}_{1:n+1}))] \le \alpha - \Delta(t)$ (e.g., $t = \alpha - \Delta(t)$ when $\widehat{R}_{\mathcal{D}_{1:n+1}}(A_t^*) \le t$), then $\E[L_{n+1}(A_t(\mathcal{D}_{1:n}))] \le \alpha$.
\end{theorem}

\paragraph{Practical Bootstrap Rule}
Theorem~\ref{thm:crcc} requires exchangeability of $\mathcal{D}_{1:n+1}$, symmetry of $A_t$, and knowledge of the population stability $\Delta(t)$ for a fixed $t$. Because $\Delta(t)$ is unknown in practice, \textsc{TriCal-CRC} follows Sections~2.4 and~3 of Angelopoulos~\cite{angelopoulos2026nonmonotonic} to estimate it via bootstrap. Specifically, we draw $B{=}50$ bootstrap replicates $\mathcal{D}^{(b)} \sim \widehat{P}_n^{n+1}$ from $\mathcal{D}_{\mathrm{cal}}$ (where $B{=}50$ is our experimental setting), evaluate each replicate's leave-one-out stability $\Delta^{(b)} = \frac{1}{n+1}\sum_{i=1}^{n+1}[L_i^{(b)}(A_\alpha(\mathcal{D}_{-i}^{(b)})) - L_i^{(b)}(A_\alpha(\mathcal{D}^{(b)}))]$, and form the nonnegative estimate $\widehat{\Delta}_{\mathrm{boot}} = (\frac{1}{B}\sum_{b=1}^{B}\Delta^{(b)})_+$. The selector then runs $A_{\alpha'}$ at the adjusted level $\alpha' = \alpha - \widehat{\Delta}_{\mathrm{boot}}$, enforcing the finite-sample empirical ceiling $(\sum_{i=1}^n L_i + 1)/(n+1) \le \alpha'$. We separate Theorem~\ref{thm:crcc} from this practical rule transparently. Replacing the unknown population quantity $\Delta(t)$ with the data-dependent estimate $\widehat{\Delta}_{\mathrm{boot}}$ is an empirical approximation, and the deployed-conditional risk reported in Section~\ref{sec:experiments} is an empirical diagnostic rather than a corollary of Theorem~\ref{thm:crcc}. Whenever an exact finite-sample distribution-free certificate is required, practitioners should deploy \textsc{TriCal-LTT}.

\subsection{Track B: Zero-Split Uniform Exact Bretz \textup{\textsc{TriCal-LTT}}}
\label{sec:trical_ltt}

To achieve exact finite-sample PAC risk control without splitting $\mathcal{D}_{\mathrm{cal}}$, Track~B casts policy certification as a multiple hypothesis testing problem over $\Lambda$. Each grid point $u = (M, \tau) \in \Lambda$ is paired with the null hypothesis $H_u: \mathcal{R}(u) > \alpha$, so rejecting $H_u$ certifies that policy $u$ has true risk at most $\alpha$. Theorem~\ref{thm:ltt} below requires only that every local $p$-value $p_u$ be finite-sample super-uniform under $H_u$, without fixing a specific test family. Under i.i.d.\ calibration units, we instantiate $p_u$ to match each benchmark's loss:
\begin{itemize}
    \item \textbf{Question-level binary losses (TriviaQA):} Exact Clopper--Pearson \emph{lower-tail} binomial $p$-value for i.i.d.\ Bernoulli units~\cite{clopper1934use}, $p_u = \Prob_{\mathrm{Bin}(n,\alpha)}(S \le S_u) = \sum_{k=0}^{S_u}\binom{n}{k}\alpha^k(1-\alpha)^{n-k}$, with $S_u = \sum_{i=1}^n L_i(u)$.
    \item \textbf{Story-level bounded losses (CoQA):} Predictable Waudby-Smith--Ramdas (WSR) betting supermartingale $p$-value~\cite{waudbysmith2024estimating} over i.i.d.\ stories $g \in \{1,\dots,n\}$ processed in an independent random calibration order, with a provably strictly positive betting cap $\lambda_s \le \frac{0.75}{1-\alpha}$ (\ref{app:wsr}).
\end{itemize}

\paragraph{Fully Symmetric Uniform Bretz Graph}
Testing all $|\Lambda|{=}320$ policies with a flat 2D Holm correction~\cite{holm1979simple} divides $\delta$ equally across the entire grid ($\delta/320 \approx 1.6{\times}10^{-4}$), severely eroding deployment power. Conversely, hand-picking specific budget anchors risks overfitting the test schedule to particular models or datasets. We instead use a graphical multiple test~\cite{bretz2009graphical} parameterized by initial node weights $w^{(0)}$ and a directed transition matrix $G^{(0)}$. Finite-sample PAC validity in Theorem~\ref{thm:ltt} requires only that the initial weights be nonnegative and sum to $1$ and that each row of $G^{(0)}$ be nonnegative, zero on the diagonal, and sum to at most $1$. Within this valid family, we design a \emph{fully symmetric} spine-and-rib graph governed by a single global branch scalar $g_v \in (0, 1)$.

All initial error weight starts at the least restrictive policy $u_0 = (M_{\max},\tau_0)$, setting $w^{(0)}_{u_0} = 1$ and $w^{(0)}_u = 0$ elsewhere. Because no other node has positive weight until $u_0$ is rejected, deploying any policy is \emph{algebraically equivalent} to passing the single test $p_{u_0} \le \delta$, which preserves full single-test entry power regardless of downstream transitions. Returning \texttt{NO-DEPLOY} therefore signals insufficient statistical evidence at $u_0$ (since $M$ is non-monotone, failing at $u_0$ does not prove that every smaller $M$ is infeasible). Once $u_0$ is rejected, weight propagates leftward along the top spine and downward along each column. Specifically, for every column $M \in \{2,\dots,M_{\max}\}$, the top node $(M,\tau_0)$ sends weight $1{-}g_v$ horizontally to $(M{-}1,\tau_0)$ and $g_v$ vertically to $(M,\tau_1)$, while $M{=}1$ contains only one cluster and needs no vertical chain. Exploiting weak vertical monotonicity in $\tau$, each internal vertical edge passes $100\%$ of its weight downward ($G^{(0)}_{(M,\tau_j),(M,\tau_{j+1})} = 1.0$ for $1 \le j < T{-}1$), and the bottom node $(M,\tau_{T-1})$ recycles $100\%$ of its weight back to the spine at $(M{-}1,\tau_0)$ via $G^{(0)}_{(M,\tau_{T-1}),(M{-}1,\tau_0)} = 1.0$.

In our experiments, we set $g_v{=}0.02$, which retains $(1-g_v)^{M_{\max}-1} \approx 0.68$ of the initial weight along the horizontal spine across all 19 budget steps without singling out special columns. This scalar is a design choice affecting post-entry cost efficiency rather than entry deployment or validity: sweeping $g_v \in \{0.01, 0.02, 0.04\}$ or replacing the uniform spine with a dyadic ladder changes $J_8$ by at most $1.3\%$ across all settings (Section~\ref{sec:ablations}). Setting $g_v{=}0$ recovers our 1D $M$-only ($\tau{=}\tau_0$) specialization, which routes $100\%$ of $\delta$ horizontally along $M$.

\begin{algorithm}[!tbp]
\linespread{1.12}\selectfont
\caption{\textsc{TriCal-LTT} (Zero-Split Uniform Exact Bretz 2D LTT)}
\label{alg:bretz}
\small
\begin{algorithmic}[1]
\Require Calibration losses $L_{1:n}$, empirical sizes $\widehat{\mathrm{Size}}$, target risk $\alpha$, PAC level $\delta$, cost weight $\beta$, branch scalar $g_v{=}0.02$.
\State Initialize $(w, G) \leftarrow (w^{(0)}, G^{(0)})$, active index set $\mathcal{I} \leftarrow \Lambda$, certified set $\widehat{\Lambda}_{\mathrm{safe}} \leftarrow \emptyset$.
\While{$\exists\, u \in \mathcal{I}$ with $w_u > 0$ and $p_u \le w_u \delta$}
    \State Reject $H_u$: $\widehat{\Lambda}_{\mathrm{safe}} \leftarrow \widehat{\Lambda}_{\mathrm{safe}} \cup \{u\}$, $\mathcal{I} \leftarrow \mathcal{I} \setminus \{u\}$.
    \State \textbf{Update weights:} $\forall v \in \mathcal{I},\; w_v \leftarrow w_v + w_u G_{u,v}$; set $w_u \leftarrow 0$.
    \State \textbf{Exact Bretz rewiring:} $\forall v, v' \in \mathcal{I}$ ($v \neq v'$):
    \[
        G_{v,v'} \leftarrow \begin{cases}
            \dfrac{G_{v,v'} + G_{v,u} G_{u,v'}}{1 - G_{v,u} G_{u,v}} & \text{if } G_{v,u} G_{u,v} < 1, \\
            0 & \text{otherwise.}
        \end{cases}
    \]
\EndWhile
\If{$\widehat{\Lambda}_{\mathrm{safe}} = \emptyset$} \Return \texttt{NO-DEPLOY} \EndIf
\State \Return $(M^*, \tau^*) = \arg\min_{(M,\tau)\in\widehat{\Lambda}_{\mathrm{safe}}}\big(M + \beta\,\widehat{\mathrm{Size}}(M,\tau)\big)$ \Comment{ties broken by traversal order: smallest $M$, largest $\tau$}
\end{algorithmic}
\end{algorithm}

\begin{theorem}[Exact Finite-Sample PAC Validity of \textsc{TriCal-LTT}]
\label{thm:ltt}
Suppose every local $p$-value $p_u$ is super-uniform under $H_u$ ($\Prob(p_u \le t) \le t$ for all $t \in [0,1]$ whenever $\mathcal{R}(u) > \alpha$). Then Algorithm~\ref{alg:bretz} satisfies strong $\mathrm{FWER}$ control:
\begin{equation}
\label{eq:fwer}
\Prob\Big(\exists\, u \in \widehat{\Lambda}_{\mathrm{safe}} : \mathcal{R}(u) > \alpha\Big) \;\le\; \delta.
\end{equation}
Consequently, for \emph{any} data-dependent selection rule over $\widehat{\Lambda}_{\mathrm{safe}}$, including minimizing empirical joint cost $J_\beta(M,\tau)$ in Line~9, the deployed policy $\widehat{\theta}$ satisfies $\Prob(\mathcal{R}(\widehat{\theta}) > \alpha) \le \delta$, without any monotonicity assumption along $M$ and without calibration splitting.
\end{theorem}

\begin{proof}[Proof sketch]
By construction, $\sum_u w^{(0)}_u = 1$, $G^{(0)}_{u,v} \ge 0$, $G^{(0)}_{u,u}=0$, and $\sum_v G^{(0)}_{u,v} \le 1$. Algorithm~\ref{alg:bretz} implements the exact closed-testing shortcut of Bretz et al.~\cite{bretz2009graphical} (Theorem~1), guaranteeing strong FWER $\le \delta$ and rejection-set invariance to traversal order without requiring independence across grid hypotheses. Since the error event $\{\mathcal{R}(\widehat{\theta}) > \alpha\}$ implies $\{\exists\, u \in \widehat{\Lambda}_{\mathrm{safe}} : \mathcal{R}(u) > \alpha\}$, the PAC bound holds for arbitrary post-certification selection over $\widehat{\Lambda}_{\mathrm{safe}}$ (full proof in \ref{app:proofs}).
\end{proof}

\section{Experiments}
\label{sec:experiments}

\subsection{Experimental Setup}
\label{sec:setup}

\paragraph{Benchmarks, Models, and Splitting Protocol}
We evaluate on the two English open-ended QA datasets released in the \textsc{MiRD} benchmark~\cite{hu2026mird}, each paired with two automatic admissibility oracles to form four benchmark--oracle pairs across \textbf{8 open-weight LLMs} (\textbf{14 model--dataset pairs}). For each model and dataset, the cached evaluation \emph{pool} stores 20 pre-generated candidate answers per query together with pairwise semantic similarities and oracle correctness labels: \textbf{\textsc{TriviaQA-Sim/Ent}}~\cite{joshi2017triviaqa} covers 8 LLMs (\texttt{Llama-3.1-70B/8B}, \texttt{Qwen2.5-14B/7B/3B}, \texttt{OpenChat-3.5}, and \texttt{Vicuna-13B/7B} over $N{=}8{,}000$ questions), while \textbf{\textsc{CoQA-Sim/Ent}}~\cite{reddy2019coqa} covers 6 LLMs ($7{,}983$ turns grouped into $500$ independent stories). To test sensitivity to the risk budget, our experimental protocol evaluates two $\alpha$ tiers per pair (8 settings total): \textsc{TriviaQA-Sim} at $\alpha{\in}\{10\%, 6\%\}$, and \textsc{TriviaQA-Ent}, \textsc{CoQA-Sim}, and \textsc{CoQA-Ent} each at $\alpha{\in}\{25\%, 30\%\}$, using PAC level $\delta{=}0.05$ and default cost weight $\beta{=}8$. Every setting averages over \textbf{200 independent 50/50 random splits} of the cached pool, splitting by question on TriviaQA ($4{,}000/4{,}000$) and strictly by story on CoQA ($250/250$ stories) so that calibration and test units remain independent. All methods reuse the same cached generations, $0.60$ greedy clustering, and oracle labels with zero new LLM queries.

\paragraph{Native External Baselines vs.\ Internal Grid Specializations}
Main tables compare exclusively against \textbf{native uncapped published baselines} grouped by statistical regime:
\begin{itemize}
    \item \textbf{Track A (Marginal, fixed $M{=}20$):} \textsc{ConU}~\cite{wang2024conu} and \textsc{MiRD}~\cite{hu2026mird} compared against \textsc{TriCal-CRC}.
    \item \textbf{Two-Stage Hybrid (unclustered):} Verbatim two-stage black-box \textsc{SAFER}~\cite{wang2026safer} (\ref{app:safer}), which chooses a minimal sampling budget $\hat{s} \le 20$ in Stage~I via exact Clopper--Pearson on TriviaQA or story-level WSR on CoQA at $\delta{=}0.05$ (with \texttt{NO-DEPLOY} abstention) and then runs Stage-II conditional CRC filtering over $\mathcal{D}_{\mathrm{cal}}(\hat{s})$ using the causal prefix black-box consistency score from Appendix~E.3 of~\cite{wang2026safer}. Because \textsc{SAFER} requires partitioning $\alpha = \alpha_1 + (1{-}\alpha_1)\beta_f$, we evaluate both its \emph{balanced} split ($\alpha_1{=}\beta_f{=}1{-}\sqrt{1{-}\alpha}$, matching Table~1 of~\cite{wang2026safer}) and a generous \emph{sampling-heavy} split ($\alpha_1{=}0.80\alpha$, $\beta_f{=}(\alpha{-}\alpha_1)/(1{-}\alpha_1)$).
    \item \textbf{Track B (Unified PAC):} \textsc{CLM}~\cite{quach2024conformal} (\ref{app:clm}), running native uncapped 20/80 split Pareto-sequence LTT with black-box prefix similarity scores and identical local $p$-values.
\end{itemize}
To isolate the contribution of each grid coordinate and test graph, Section~\ref{sec:ablations} separately dissects three internal specializations of our 2D grid: \textbf{1D $M$-only} (restricting $\Lambda$ to $\tau{=}\tau_0$, with $g_v{=}0$ on Track~B), \textbf{1D $\tau$-only ($M{=}20$)}, and \textbf{2D-Holm-LTT} (flat 320-point Holm).

\paragraph{Metrics and Statistical Rigor}
We track deployment, risk, and efficiency separately so that abstention never obscures test-time behavior. \textbf{Dep\%} is the fraction of calibration splits across models and 200 trials that deploy a policy. \textbf{Risk\%} reports unconditional marginal miscoverage (counting $0$ on \texttt{NO-DEPLOY}), while \textbf{CondR\%} reports empirical deployed-conditional miscoverage so that $\text{Risk} = \text{Dep} \times \text{CondR}$. On deployed splits, we measure \textbf{Calls} ($M$, LLM generations per query), \textbf{Size} ($|\Cset|$), and \textbf{Joint Cost} ($J_8 = M + 8|\Cset|$), aggregating all three via deployment-weighted pooled means so that $J_8 = \text{Calls} + 8\times\text{Size}$ holds exactly. For Track~B, \textbf{MaxViol\%} checks finite-pool PAC compliance by taking the worst-model exceedance rate across $T{=}200$ splits:
\begin{equation}
\label{eq:maxviol}
\mathrm{MaxViol} = \max_{m}\,\frac{1}{T}\sum_{t=1}^{T}\Ind\big[\text{deployed}_{m,t} \;\land\; R_{\mathrm{pool}}(\widehat{\theta}_{m,t}) > \alpha\big],
\end{equation}
where $R_{\mathrm{pool}}(\theta)$ is the empirical risk of policy $\theta$ over the entire cached pool of model $m$ and \texttt{NO-DEPLOY} contributes zero exceedance. All head-to-head external comparisons (Table~\ref{tab:paired}, Fig.~\ref{fig:sota}b) restrict strictly to the \emph{exact same co-deployed splits} so that cost averages are never biased by differing deployment sets. We quantify uncertainty with two complementary 95\% bootstrap confidence intervals: paired 200-split CIs in Table~\ref{tab:paired} capture split variability over the cached pool, while independent-unit CIs over test questions or stories on the canonical split capture test-unit sampling variability.

\begin{table}[!htbp]
\centering
\linespread{1.05}\selectfont
\caption{Main comparison across two English QA datasets paired with two automatic admissibility oracles (200 splits: question-level on TriviaQA across 8 LLMs; story-level across 500 independent stories on CoQA across 6 LLMs; default $\beta{=}8$, $J_8{=}M{+}8|\widehat{C}|$). External baselines run in native uncapped form across three regimes: fixed-$M{=}20$ marginal wrappers (\textsc{ConU}, \textsc{MiRD}), verbatim two-stage unclustered \textsc{SAFER} (\ref{app:safer}; balanced $\alpha_1{=}\beta_f{=}1{-}\sqrt{1{-}\alpha}$ and sampling-heavy $\alpha_1{=}0.8\alpha$, $\delta{=}0.05$), and split-data PAC \textsc{CLM}. \textbf{Risk\%} is unconditional marginal miscoverage (0 on \texttt{NO-DEPLOY}); \textbf{Calls} (generations/query) and $\mathbf{J_8}$ are deployment-weighted pooled means over all deployed splits (set sizes and co-deployed paired CIs appear in Table~\ref{tab:paired} and Section~\ref{sec:main_results}). \textcolor{violred}{\textsuperscript{\dag}} indicates risk exceeding $\alpha$.}
\label{tab:main}
\setlength{\tabcolsep}{3.0pt}
\resizebox{\textwidth}{!}{%
\begin{tabular}{l cccc cccc cccc cccc}
\toprule
Method & \multicolumn{4}{c}{TriviaQA-Sim ($\alpha{=}10\%$)} & \multicolumn{4}{c}{TriviaQA-Ent ($\alpha{=}25\%$)} & \multicolumn{4}{c}{CoQA-Sim ($\alpha{=}25\%$)} & \multicolumn{4}{c}{CoQA-Ent ($\alpha{=}25\%$)} \\
\cmidrule(lr){2-5}\cmidrule(lr){6-9}\cmidrule(lr){10-13}\cmidrule(lr){14-17}
 & Dep\% & Risk\% & Calls & $J_8$ & Dep\% & Risk\% & Calls & $J_8$ & Dep\% & Risk\% & Calls & $J_8$ & Dep\% & Risk\% & Calls & $J_8$ \\
\midrule
\multicolumn{17}{l}{\textit{Track A: Marginal Expected Risk Control ($\mathbb{E}[L] \le \alpha$; fixed-$M{=}20$ baselines vs.\ 2D \textup{\textsc{TriCal-CRC}})}} \\
\textsc{ConU} ($M{=}20$) & 100.0 & 9.4 & 20.00 & 28.00 & 100.0 & \textcolor{violred}{30.9\textsuperscript{\dag}} & 20.00 & 28.00 & 100.0 & \textcolor{violred}{35.4\textsuperscript{\dag}} & 20.00 & 28.01 & 100.0 & \textcolor{violred}{28.3\textsuperscript{\dag}} & 20.00 & 28.02 \\
\textsc{MiRD} ($M{=}20$) & 100.0 & 8.3 & 20.00 & 28.80 & 100.0 & \textcolor{violred}{27.2\textsuperscript{\dag}} & 20.00 & 32.47 & 100.0 & \textcolor{violred}{30.5\textsuperscript{\dag}} & 20.00 & 32.56 & 100.0 & 24.9 & 20.00 & 31.08 \\
\rowcolor{oursblue} \textbf{\textsc{TriCal-CRC} (Ours)} & \textbf{100.0} & \textbf{9.2} & \textbf{3.61} & \textbf{13.22} & \textbf{57.8} & \textbf{13.1} & \textbf{8.80} & \textbf{19.40} & \textbf{66.7} & \textbf{16.3} & \textbf{5.13} & \textbf{18.35} & \textbf{66.8} & \textbf{16.3} & \textbf{2.56} & \textbf{12.79} \\
\midrule
\multicolumn{17}{l}{\textit{Two-Stage Hybrid (Stage-I PAC $\delta{=}0.05$ + Stage-II Marginal CRC; unclustered raw candidates, $\alpha_1{+}\beta_f{-}\alpha_1\beta_f{=}\alpha$)}} \\
\textsc{SAFER} (bal., ICLR 2026) & 94.8 & 7.8 & 8.19 & 66.96 & 35.1 & 6.2 & 10.80 & 82.99 & 1.3 & 0.3 & 18.50 & 132.89 & 35.8 & 7.9 & 13.85 & 102.29 \\
\textsc{SAFER} ($0.8\alpha$, ICLR 2026) & 100.0 & 7.3 & 3.56 & 31.32 & 75.0 & 16.0 & 7.09 & 58.00 & 66.7 & 14.2 & 7.61 & 62.67 & 100.0 & 20.6 & 5.69 & 47.76 \\
\midrule
\multicolumn{17}{l}{\textit{Track B: Unified High-Probability Finite-Sample PAC Certification ($\mathbb{P}(\mathcal{R} > \alpha) \le \delta{=}0.05$)}} \\
\textsc{CLM} (ICLR 2024) & 81.9 & 6.4 & 14.68 & 25.34 & 18.2 & 3.2 & 6.85 & 16.97 & 61.2 & 13.5 & 16.44 & 34.69 & 66.7 & 13.7 & 13.36 & 27.13 \\
\rowcolor{oursteal} \textbf{\textsc{TriCal-LTT} (Ours)} & \textbf{100.0} & \textbf{8.4} & \textbf{4.69} & \textbf{14.86} & \textbf{38.9} & \textbf{8.2} & \textbf{8.77} & \textbf{19.73} & \textbf{66.7} & \textbf{15.0} & \textbf{7.08} & \textbf{22.63} & \textbf{66.7} & \textbf{14.9} & \textbf{3.27} & \textbf{14.96} \\
\bottomrule
\end{tabular}%
}
\end{table}

\subsection{Main Results}
\label{sec:main_results}

\begin{figure}[!t]
    \centering
    \includegraphics[width=0.95\textwidth]{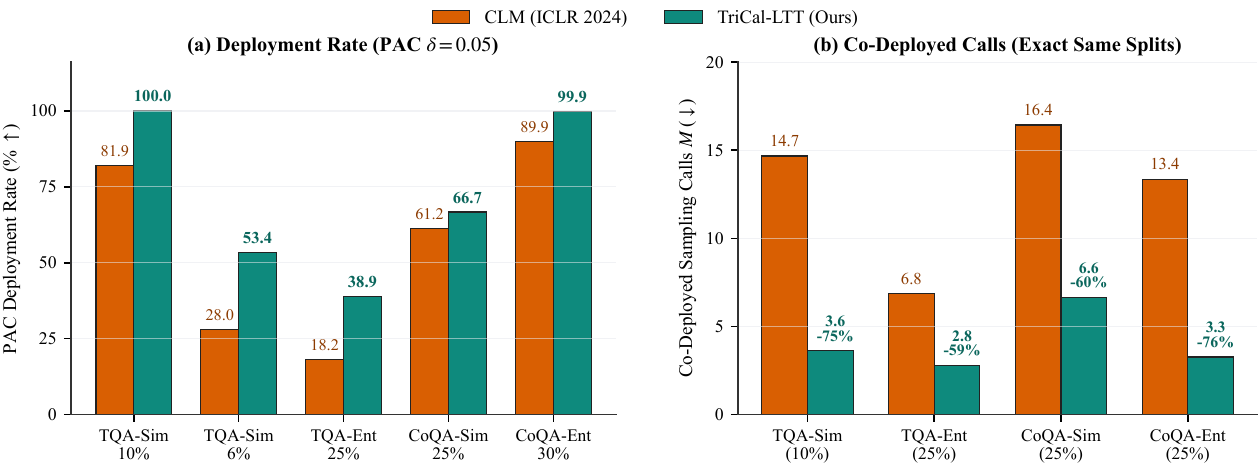}
    \caption{\textbf{Track~B PAC comparison: \textsc{TriCal-LTT} vs.\ native \textsc{CLM} (200 splits, $\delta{=}0.05$, $\beta{=}8$).} \textbf{(a)} PAC deployment rate across all five non-saturated settings: zero-split Uniform Bretz lifts deployment by $+5.5$ to $+25.4$~pp (up to $2.1\times$) with empirical finite-pool exceedance $\le 0.5\%$. \textbf{(b)} Co-deployed generations per query on the \emph{exact same splits}: \textsc{TriCal-LTT} cuts generations by 59\%--76\% while shrinking set size by 10\%--17\% (Table~\ref{tab:paired}).}
    \label{fig:sota}
\end{figure}

Table~\ref{tab:main}, Fig.~\ref{fig:sota}, and Table~\ref{tab:paired} summarize our 200-split evaluation across all 8 settings (complete per-model risk diagnostics and performance appear in Appendix Tables~\ref{tab:app_tqa_sim}--\ref{tab:app_coqa_ent}).

\paragraph{Track A: Empirical Risk Control with 56\%--90\% Fewer Generations}
Native \textsc{ConU} omits missed calibration queries and exceeds $\alpha$ on 6/8 settings, reaching 35.5\% against $\alpha{=}25\%$ on CoQA-Sim. \textsc{MiRD} compresses prediction sets via semantic clustering, yet it always pays 20 generations and lacks a \texttt{NO-DEPLOY} gate, exceeding $\alpha$ on 4/8 settings (30.5\% on CoQA-Sim and 27.2\% on TriviaQA-Ent). Per-model diagnostics in Appendix Tables~\ref{tab:app_tqa_ent} and~\ref{tab:app_coqa_sim} trace \textsc{MiRD}'s exceedances to two sources: irreducible sampling miss already surpasses $\alpha$ on hard models such as \texttt{Qwen2.5-14B} on CoQA-Sim ($\Rmiss(20){=}30.3\%$), while intra-cluster medoid drift pushes clustered risk $R_{20,\tau_0}$ above $\alpha$ on models such as \texttt{Qwen2.5-3B} on CoQA-Sim ($\Rmiss(20){=}24.9\%$ rising to $R_{20,\tau_0}{=}41.9\%$) and \texttt{Qwen2.5-7B}, \texttt{Qwen2.5-3B}, and \texttt{Vicuna-7B} on TriviaQA-Ent (crossing $25\%$). \textbf{\textsc{TriCal-CRC}} cleanly abstains on those infeasible models and empirically keeps both pooled unconditional and deployed-conditional risk at or below $\alpha$ across all 8 settings. At the same time, it cuts generations per query by \textbf{56\%--90\%} (down to $3.61$ on TriviaQA-Sim 10\%, $5.13$ on CoQA-Sim 25\%, $2.56$ on CoQA-Ent 25\%, and $2.08$ on TriviaQA-Ent 30\%) and reduces $J_8$ by \textbf{37\%--62\%} relative to \textsc{MiRD}, with every 95\% CI strictly below zero (Table~\ref{tab:paired}).

\paragraph{Comparison Against Verbatim Two-Stage \textup{\textsc{SAFER}}}
Table~\ref{tab:main} exposes how strongly decoupled two-stage \textsc{SAFER} depends on the manual risk split $(\alpha_1, \beta_f)$. Under the balanced split (\textsc{SAFER}~(bal.)), halving the Stage-I budget collapses deployment on harder settings ($1.3\%$ on CoQA-Sim 25\%, $35.8\%$ on CoQA-Ent 25\%, and $37.8\%$ on TriviaQA-Sim 6\%) and inflates sampling to $8.19$--$18.50$ generations ($J_8{=}66.96$--$132.89$). Shifting 80\% of the risk budget into Stage~I (\textsc{SAFER}~($0.8\alpha$)) restores high deployment and lowers sampling to $3.25$--$8.53$ calls, even surpassing clustered methods on high-drift tasks such as TriviaQA-Ent 25\% ($75.0\%$) and CoQA-Ent 25\% ($100.0\%$) because skipping semantic clustering avoids medoid drift.

Retaining unclustered raw generations to preserve Stage-I monotonicity carries a heavy set-size penalty, however, because duplicate strings remain in the output set ($3.09$--$8.35$ under $0.8\alpha$ and $7.35$--$14.30$ under balanced splitting), pushing $J_8$ to $28.01$--$75.30$. Evaluated on the \emph{exact same co-deployed splits} across all 8 settings, \textbf{\textsc{TriCal-LTT}} cuts set size by \textbf{58\%--78\%} and reduces $J_8$ by \textbf{47\%--64\%} against \textsc{SAFER}~($0.8\alpha$) ($\Delta J_8 \in [-40.10, -13.26]$, with every 95\% CI strictly negative, such as $22.57$ vs.\ $62.67$ on CoQA-Sim 25\% and $14.93$ vs.\ $31.32$ on TriviaQA-Sim 10\%) and by \textbf{78\%--90\%} against \textsc{SAFER}~(bal.) ($\Delta J_8 \in [-119.43, -52.43]$), while also using fewer generations on 4/8 settings against \textsc{SAFER}~($0.8\alpha$) and on all 8/8 settings against \textsc{SAFER}~(bal.). Moreover, the empirical Stage-II diagnostics directly corroborate the mixed PAC--CRC composition gap in Eq.~\eqref{eq:safer_comp}. \textsc{SAFER}'s Stage-II conditional filtering risk $q(\hat{s},\hat{t})$ exceeds $\beta_f$ on up to \textbf{13.5\%--20.0\%} of splits under \textsc{SAFER}~(bal.) (TriviaQA-Sim 10\% and 6\%, TriviaQA-Ent 30\%) and \textbf{14.5\%} under \textsc{SAFER}~($0.8\alpha$) (TriviaQA-Sim 6\%), reaching $3\times$--$4\times$ above $\delta{=}5\%$ even with conservative discrete tie-slack.

\begin{table}[!htbp]
\centering
\linespread{1.05}\selectfont
\caption{Multi-$\alpha$ sensitivity and strictly co-deployed paired evaluation across all 8 settings (200 splits, $\beta{=}8$; Calls = generations/query). Every Track~B row compares \textsc{TriCal-LTT} and \textsc{CLM} on the \emph{exact same} co-deployed splits; \textbf{MaxViol\%} reports the worst-model empirical finite-pool exceedance rate across 200 splits ($\le 0.5\% \ll \delta{=}5\%$, counting \texttt{NO-DEPLOY} as zero exceedance). Brackets show paired 200-split 95\% bootstrap CIs over co-deployed splits (measuring split variability on the cached pool); independent-unit 95\% CIs over test questions/stories on the canonical split are likewise strictly negative across all 8/8 settings ($[-17.6, -10.0]$ on Track~A; $[-13.3, -6.9]$ on Track~B).}
\label{tab:paired}
\setlength{\tabcolsep}{3.0pt}
\resizebox{\textwidth}{!}{%
\begin{tabular}{lc cccc cccccc}
\toprule
Task & $\alpha$ & \multicolumn{4}{c}{Track A Paired: \textsc{TriCal-CRC} vs.\ \textsc{MiRD} ($M{=}20$)} & \multicolumn{6}{c}{Track B Paired (Same Co-Deployed Splits): \textsc{TriCal-LTT} vs.\ \textsc{CLM}} \\
\cmidrule(lr){3-6}\cmidrule(lr){7-12}
 & & CondR\% & Calls & Size & $\Delta J_8$ [95\% CI] & Dep\% (Ours/CLM) & MaxViol\% & Calls (Ours/CLM) & Size (Ours/CLM) & $J_8$ (Ours/CLM) & $\Delta J_8$ [95\% CI] \\
\midrule
TriviaQA-Sim & 10\% & 9.2 & \textbf{3.61} & 1.20 & \textbf{-15.58 [-15.7, -15.4]} & \textbf{100.0} / 81.9 & 0.0 & \textbf{3.63} / 14.68 & \textbf{1.20} / 1.33 & \textbf{13.23} / 25.34 & \textbf{-12.11 [-12.4, -11.8]} \\
TriviaQA-Sim & 6\% & 5.8 & \textbf{8.71} & 1.35 & \textbf{-11.48 [-11.8, -11.2]} & \textbf{53.4} / 28.0 & 0.5 & \textbf{6.43} / 14.33 & \textbf{1.31} / 1.42 & \textbf{16.94} / 25.66 & \textbf{-8.72 [-9.3, -8.1]} \\
TriviaQA-Ent & 25\% & 22.7 & \textbf{8.80} & 1.33 & \textbf{-11.28 [-11.6, -11.0]} & \textbf{38.9} / 18.2 & 0.0 & \textbf{2.80} / 6.85 & \textbf{1.14} / 1.27 & \textbf{11.89} / 16.97 & \textbf{-5.08 [-6.0, -4.2]} \\
TriviaQA-Ent & 30\% & 26.5 & \textbf{2.08} & 1.05 & \textbf{-17.49 [-17.6, -17.4]} & \textbf{62.5} / 62.5 & 0.5 & \textbf{2.62} / 13.16 & \textbf{1.12} / 1.22 & \textbf{11.60} / 22.94 & \textbf{-11.34 [-11.7, -11.0]} \\
CoQA-Sim & 25\% & 24.5 & \textbf{5.13} & 1.65 & \textbf{-13.38 [-13.7, -13.1]} & \textbf{66.7} / 61.2 & 0.5 & \textbf{6.64} / 16.44 & \textbf{1.90} / 2.28 & \textbf{21.85} / 34.69 & \textbf{-12.84 [-13.1, -12.5]} \\
CoQA-Sim & 30\% & 29.1 & \textbf{2.43} & 1.26 & \textbf{-16.22 [-16.4, -16.0]} & \textbf{66.7} / 66.7 & 0.0 & \textbf{3.14} / 13.57 & \textbf{1.45} / 1.72 & \textbf{14.77} / 27.32 & \textbf{-12.55 [-12.8, -12.3]} \\
CoQA-Ent & 25\% & 24.4 & \textbf{2.56} & 1.28 & \textbf{-16.72 [-16.8, -16.6]} & \textbf{66.7} / 66.7 & 0.5 & \textbf{3.27} / 13.36 & \textbf{1.46} / 1.72 & \textbf{14.96} / 27.13 & \textbf{-12.17 [-12.3, -12.0]} \\
CoQA-Ent & 30\% & 28.2 & \textbf{2.97} & 1.17 & \textbf{-16.93 [-17.1, -16.8]} & \textbf{99.9} / 89.9 & 0.0 & \textbf{3.73} / 8.71 & \textbf{1.27} / 1.42 & \textbf{13.86} / 20.05 & \textbf{-6.20 [-6.5, -5.9]} \\
\bottomrule
\end{tabular}%
}
\end{table}

\paragraph{Track B: Zero-Split PAC Certification vs.\ Native \textup{\textsc{CLM}}}
Across all 8 settings (14 model--dataset pairs), \textbf{\textsc{TriCal-LTT}} keeps worst-model empirical finite-pool exceedance within \textbf{0.0\%--0.5\%} ($\ll \delta{=}5\%$), an empirical check consistent with Theorem~\ref{thm:ltt}. Comparing complete systems, \textsc{TriCal-LTT} lifts PAC deployment substantially on every non-saturated setting: $+18.1$~pp on TriviaQA-Sim 10\% ($100.0\%$ vs.\ $81.9\%$), $+25.4$~pp on TriviaQA-Sim 6\% ($53.4\%$ vs.\ $28.0\%$), $2.1\times$ on TriviaQA-Ent 25\% ($38.9\%$ vs.\ $18.2\%$), $+5.5$~pp on CoQA-Sim 25\% ($66.7\%$ vs.\ $61.2\%$), and $+10.0$~pp on CoQA-Ent 30\% ($99.9\%$ vs.\ $89.9\%$). This extra deployment explains why all-deployed $J_8$ in Table~\ref{tab:main} can exceed co-deployed $J_8$ in Table~\ref{tab:paired} (for instance, $19.73$ vs.\ $11.89$ on TriviaQA-Ent 25\%): the additional $+20.7$~pp of splits newly certified by \textsc{TriCal-LTT} come from harder models (\texttt{Qwen2.5-14B}, \texttt{OpenChat-3.5}, and \texttt{Vicuna-13B} in Appendix Table~\ref{tab:app_tqa_ent}) where \textsc{CLM} abstains at 0\% and deeper sampling is genuinely required. When restricted to the \emph{exact same co-deployed splits} (Table~\ref{tab:paired}, Fig.~\ref{fig:sota}b), \textsc{TriCal-LTT} cuts generations by \textbf{55\%--80\%}, shrinks set size by \textbf{7\%--17\%}, and lowers $J_8$ by \textbf{30\%--49\%}, with every paired 95\% CI strictly negative.

\subsection{Dissecting the 2D Grid and Graph Stability}
\label{sec:ablations}

\begin{table}[!htbp]
\centering
\linespread{1.05}\selectfont
\caption{Internal 1D/2D grid specializations and Track~B graph sensitivity (200 splits, $\beta{=}8$; all-deployed pooled averages). On Track~A, 2D \textsc{TriCal-CRC} cuts $J_8$ by 46\%--58\% vs.\ 1D $\tau$-only ($M{=}20$) and improves over our 1D $M$-only ($\tau{=}\tau_0$) specialization on size and $J_8$ across all four tasks (up to $-0.09$ size, $-0.68$ $J_8$). On Track~B, Uniform Exact Bretz raises entry deployment over flat \textsc{2D-Holm} by up to $+28.4$~pp on CoQA-Ent 30\% (and $+27.0$~pp on TQA-Sim 6\%) while cutting generations by 25\%--30\% on matched-deployment tasks (TQA-Sim 10\%, CoQA-Sim 30\%, and per-model co-deployed comparisons). Identical Dep\% across $g_v \in \{0.01,0.02,0.04\}$ and dyadic ladders holds algebraically by entry-node equivalence ($p_{u_0}\le\delta$), while post-entry $J_8$ varies by at most $1.3\%$ across all settings.}
\label{tab:ablations}
\setlength{\tabcolsep}{2.8pt}
\resizebox{\textwidth}{!}{%
\begin{tabular}{l cccc cccc cccc cccc}
\toprule
Framework Variant & \multicolumn{4}{c}{TQA-Sim 10\%} & \multicolumn{4}{c}{CoQA-Sim 25\%} & \multicolumn{4}{c}{CoQA-Sim 30\%} & \multicolumn{4}{c}{CoQA-Ent 30\%} \\
\cmidrule(lr){2-5}\cmidrule(lr){6-9}\cmidrule(lr){10-13}\cmidrule(lr){14-17}
 & Dep\% & Calls & Size & $J_8$ & Dep\% & Calls & Size & $J_8$ & Dep\% & Calls & Size & $J_8$ & Dep\% & Calls & Size & $J_8$ \\
\midrule
\multicolumn{17}{l}{\textit{Track A Internal Grid Specializations (Empirical Marginal Risk Control, $\beta{=}8$)}} \\
1D $\tau$-only ($M{=}20$) CRC & 100.0 & 20.00 & 1.18 & 29.40 & 66.7 & 20.00 & 1.73 & 33.83 & 66.7 & 20.00 & 1.10 & 28.82 & 100.0 & 20.00 & 1.13 & 29.06 \\
1D $M$-only ($\tau{=}\tau_0$) CRC & 100.0 & 3.59 & 1.22 & 13.34 & 66.7 & 5.10 & 1.73 & 18.94 & 66.7 & 2.42 & 1.35 & 13.21 & 100.0 & 2.88 & 1.23 & 12.70 \\
\rowcolor{oursblue} \textbf{\textsc{TriCal-CRC} (Full 2D)} & \textbf{100.0} & \textbf{3.61} & \textbf{1.20} & \textbf{13.22} & \textbf{66.7} & \textbf{5.13} & \textbf{1.65} & \textbf{18.35} & \textbf{66.7} & \textbf{2.43} & \textbf{1.26} & \textbf{12.53} & \textbf{100.0} & \textbf{2.97} & \textbf{1.17} & \textbf{12.32} \\
\midrule
\multicolumn{17}{l}{\textit{Track B Internal Grid Specializations \& Graph Sensitivity (PAC $\delta{=}0.05$, $\beta{=}8$)}} \\
2D-Holm-LTT (flat $20{\times}16$) & 99.6 & 6.24 & 1.32 & 16.82 & 53.5 & 10.09 & 2.38 & 29.14 & 66.7 & 4.19 & 1.53 & 16.46 & 71.5 & 3.05 & 1.23 & 12.87 \\
1D $\tau$-only ($M{=}20$) LTT & 100.0 & 20.00 & 1.24 & 29.95 & 66.7 & 20.00 & 2.02 & 36.16 & 66.7 & 20.00 & 1.29 & 30.34 & 99.9 & 20.00 & 1.21 & 29.71 \\
1D $M$-only ($\tau{=}\tau_0,\,g_v{=}0$) LTT & 100.0 & 4.60 & 1.27 & 14.76 & 66.7 & 6.92 & 1.93 & 22.35 & 66.7 & 3.09 & 1.46 & 14.79 & 99.9 & 4.45 & 1.29 & 14.74 \\
\rowcolor{oursteal} \textbf{\textsc{TriCal-LTT} (Uniform Bretz, $g_v{=}0.02$)} & \textbf{100.0} & \textbf{4.69} & \textbf{1.27} & \textbf{14.86} & \textbf{66.7} & \textbf{7.08} & \textbf{1.94} & \textbf{22.63} & \textbf{66.7} & \textbf{3.14} & \textbf{1.45} & \textbf{14.77} & \textbf{99.9} & \textbf{4.55} & \textbf{1.29} & \textbf{14.86} \\
\quad Sensitivity: Uniform Bretz ($g_v{=}0.01$) & 100.0 & 4.65 & 1.27 & 14.80 & 66.7 & 6.99 & 1.93 & 22.47 & 66.7 & 3.11 & 1.45 & 14.74 & 99.9 & 4.50 & 1.29 & 14.81 \\
\quad Sensitivity: Uniform Bretz ($g_v{=}0.04$) & 100.0 & 4.78 & 1.27 & 14.97 & 66.7 & 7.23 & 1.96 & 22.91 & 66.7 & 3.21 & 1.46 & 14.89 & 99.9 & 4.68 & 1.29 & 15.02 \\
\quad Sensitivity: Dyadic Bretz ($\{20,16,8,4,2\}$, $g_v{=}0.08$) & 100.0 & 4.67 & 1.27 & 14.85 & 66.7 & 7.05 & 1.94 & 22.58 & 66.7 & 3.13 & 1.44 & 14.69 & 99.9 & 4.56 & 1.29 & 14.84 \\
\bottomrule
\end{tabular}%
}
\end{table}

\begin{figure}[!t]
    \centering
    \includegraphics[width=0.95\textwidth]{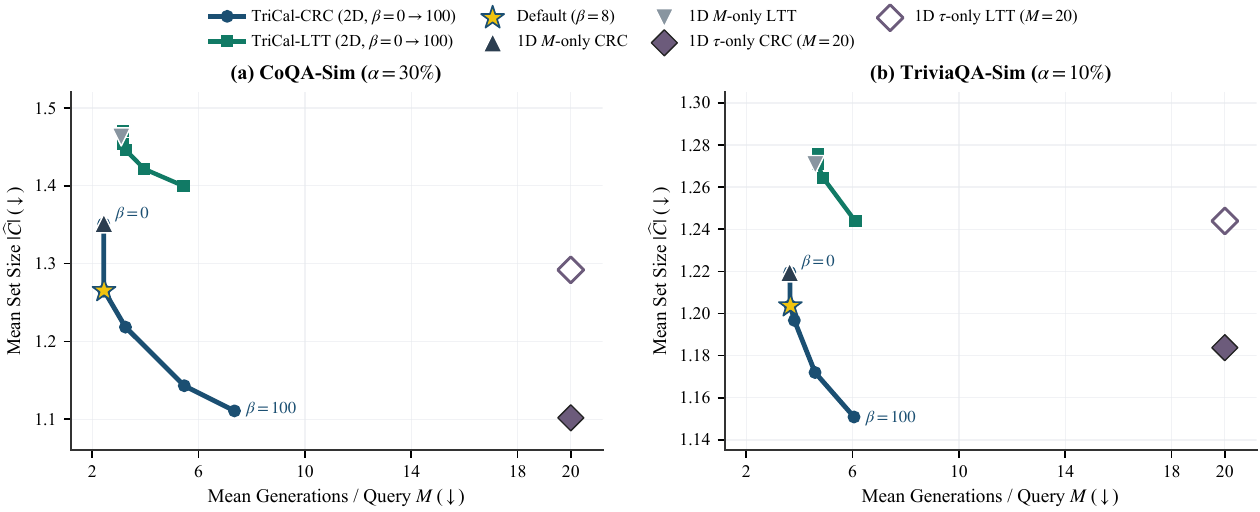}
    \caption{\textbf{Empirical 2D Calls--Size trade-offs across $\beta \in \{0, 4, 8, 20, 40, 100\}$.} \textsc{TriCal-CRC} and \textsc{TriCal-LTT} ($\star$: $\beta{=}8$) trade generations against set size via $\tau$, whereas our 1D $M$-only specialization ($\tau{=}\tau_0$, $g_v{=}0$ on LTT) stays fixed at $\tau_0$ and 1D $\tau$-only is locked at $M{=}20$ (filled diamond: CRC; open diamond: LTT). On TriviaQA-Sim 10\%, \textsc{TriCal-CRC} outperforms $M{=}20$ on \emph{both} axes.}
    \label{fig:pareto}
\end{figure}

\paragraph{Role of Budget ($M$) vs.\ Support ($\tau$) Inside \textup{\textsc{TriCal}}}
Table~\ref{tab:ablations} and Fig.~\ref{fig:pareto} separate the effects of the two grid axes by comparing three regimes: \textbf{1D $\tau$-only ($M{=}20$)}, our \textbf{1D $M$-only} specialization (fixing $\tau{=}\tau_0$ and setting $g_v{=}0$ on Track~B so that $100\%$ of $\delta$ flows horizontally along $M$), and \textbf{full 2D \textsc{TriCal}} swept across $\beta \in [0, 100]$. Note that setting $\beta{=}0$ inside full 2D still keeps the 2D selector tie-break on Track~A and the $g_v{=}0.02$ graph on Track~B, rather than collapsing algebraically to $g_v{=}0$.

Calibrating the sampling budget $M$ drives the primary compute savings on both tracks. Optimizing $M$ accounts for most of the 56\%--90\% generation reduction and 36\%--62\% $J_8$ drop over fixed-$M{=}20$ (1D $\tau$-only), while avoiding tail-cluster inflation to produce \emph{smaller} sets than $M{=}20$ on CoQA-Sim 25\%, CoQA-Ent 25\%, and TriviaQA-Sim 6\%.

Jointly calibrating the support threshold $\tau$ then adds set-size compression and $\beta$-adaptivity. On Track~A, where no multiple-testing weight is split across coordinates, full 2D \textsc{TriCal-CRC} strictly reduces set size on all 8 settings and lowers $J_8$ on 7/8 settings at $\beta{=}8$ compared to 1D $M$-only (up to $-0.09$ size and $-0.68$ $J_8$ on CoQA-Sim 30\%, 95\% CI $[-0.73, -0.64]$). On Track~B, 1D $M$-only ($g_v{=}0$) routes all of $\delta$ horizontally along $M$ and slightly edges out 2D \textsc{TriCal-LTT} by $0.10$--$0.28$ $J_8$ at $\beta{=}8$ on 3/4 Table~\ref{tab:ablations} tasks. Full 2D \textsc{TriCal-LTT} preserves identical entry deployment, however, and unlocks smooth set-size compression as $\beta$ increases (Fig.~\ref{fig:pareto}). Across $\beta \in [0, 100]$, \textsc{TriCal-CRC} traces $(2.43, 1.35)\to(7.35, 1.11)$ on CoQA-Sim 30\% and reaches $(6.05, 1.15)$ on TriviaQA-Sim 10\%, beating $M{=}20$ ($1.18$) on \emph{both} axes.

\paragraph{Graph Structure and Post-Entry Sensitivity}
Replacing flat \textsc{2D-Holm-LTT} with Uniform Exact Bretz improves both entry deployment and post-entry cost efficiency (Table~\ref{tab:ablations}). Because Uniform Bretz concentrates initial weight at $u_0$, it lifts deployment by $+28.4$~pp on CoQA-Ent 30\% ($99.9\%$ vs.\ $71.5\%$), $+27.0$~pp on TriviaQA-Sim 6\% ($53.4\%$ vs.\ $26.4\%$), $+13.8$~pp on TriviaQA-Ent 25\% ($38.9\%$ vs.\ $25.1\%$), and $+13.2$~pp on CoQA-Sim 25\% ($66.7\%$ vs.\ $53.5\%$). On CoQA-Ent 30\%, all-deployed Calls increase from $3.05$ to $4.55$ solely because Bretz newly certifies \texttt{Qwen2.5-14B} ($99.5\%$ vs.\ $12.5\%$ under Holm) and \texttt{Qwen2.5-3B} ($100\%$ vs.\ $16.5\%$ under Holm). On every model deployed by both methods, Bretz strictly reduces generations (for example, $2.03$ vs.\ $2.86$ on \texttt{Vicuna-13B} and $8.54$ vs.\ $16.92$ on \texttt{Qwen2.5-14B}).

On tasks with matched or near-matched deployment (TriviaQA-Sim 10\% and CoQA-Sim 30\%), Uniform Bretz cuts generations by 25\% ($4.69$ vs.\ $6.24$ and $3.14$ vs.\ $4.19$) and reduces $J_8$ by 10\%--12\%. On CoQA-Sim 25\%, it lowers all-deployed generations by 30\% ($7.08$ vs.\ $10.09$) despite certifying $+13.2$~pp more splits. Moreover, post-entry performance is insensitive to the exact graph wiring. Because entry deployment is fixed algebraically by $p_{u_0} \le \delta$ (Section~\ref{sec:trical_ltt}), sweeping $g_v \in \{0.01, 0.02, 0.04\}$ or substituting a dyadic ladder ($\{20, 16, 8, 4, 2\}$, $g_v{=}0.08$) leaves Dep\% unchanged while shifting post-entry $J_8$ by at most \textbf{1.3\%} across all settings ($22.47$--$22.91$ vs.\ $22.63$ on CoQA-Sim 25\%, $+1.24\%$ max).

\subsection{Model-Scale Scaling and Practical Guidance}
\label{sec:scaling_guidance}

\paragraph{Adaptive Savings Across 3B--70B Model Scales}
Per-model breakdowns (Appendix Tables~\ref{tab:app_tqa_sim}--\ref{tab:app_coqa_ent}) illustrate why a fixed budget of $M{=}20$ is poorly calibrated across model scales. On TriviaQA-Sim ($\alpha{=}10\%$), \texttt{Llama-3.1-70B} is certified at \textbf{1.0 generation and 1.00 set size} under both tracks ($-95\%$ relative to \textsc{MiRD}), and \texttt{Qwen2.5-14B} needs only $1.4$ generations under CRC and $2.2$ under LTT versus $17.5$ for \textsc{CLM}. By contrast, \texttt{Qwen2.5-3B} genuinely requires deeper sampling ($8.1$ under CRC and $10.9$ under LTT), and where \textsc{CLM} drops to \textbf{0.5\% deployment}, \textsc{TriCal-LTT} certifies 100\% of splits. On CoQA-Sim ($\alpha{=}25\%$), both tracks abstain on \texttt{Qwen2.5-14B} and \texttt{Qwen2.5-3B} (where clustered risk $R_{20,\tau_0}$ exceeds $41\%$), while compressing \texttt{Vicuna-13B} from \textsc{CLM}'s $18.7$ generations and $4.26$ set size to $7.0$ generations and $2.52$ set size under CRC, and $9.3$ generations and $3.13$ set size under LTT.

\paragraph{Operational Guidance for Practitioners}
\begin{itemize}
    \item \textbf{Choosing Track~A vs.\ Track~B:} Use \textsc{TriCal-CRC} when empirical marginal risk control suffices and maximum efficiency is the primary goal, saving an additional 1--2 generations and retaining full 2D $\tau$-pruning slack without multiple-testing penalties. Use \textsc{TriCal-LTT} whenever an auditable, distribution-free finite-sample PAC certificate ($\Prob(\mathcal{R}>\alpha)\le\delta$) is required, especially on smaller pools such as CoQA ($n{=}250$ stories).
    \item \textbf{Choosing 1D $M$-only vs.\ Full 2D and $\beta$:} When minimizing generations alone is the sole priority under PAC guarantees, our 1D $M$-only specialization ($\tau{=}\tau_0, g_v{=}0$) gives maximum horizontal power along $M$. When both compute and concise outputs matter, full 2D \textsc{TriCal} with $\beta \in [4, 10]$ (default $\beta{=}8$) balances sampling calls and set size, with further compression at $\beta \in [20, 100]$ (Fig.~\ref{fig:pareto}).
\end{itemize}

\section{Discussion, Limitations, and Conclusion}
\label{sec:conclusion}

\subsection{Limitations and Scope}
Our guarantees and evaluation operate within well-defined statistical and benchmark boundaries. All risk bounds apply strictly to oracle-defined set miscoverage under two automatic admissibility evaluators (embedding similarity $\ge 0.60$ and bidirectional DeBERTa~\cite{he2021deberta} NLI entailment) on two English QA datasets (\textsc{TriviaQA} and \textsc{CoQA}). Zero loss therefore means that at least one answer in $\Cset$ satisfies the oracle, rather than certifying human factuality or removing every incorrect candidate. On Track~A, \textsc{TriCal-CRC} follows Angelopoulos~\cite{angelopoulos2026nonmonotonic} in estimating stability via calibration bootstrap $\widehat{\Delta}_{\mathrm{boot}}$. Although this rule stays well-calibrated across all 8 settings, exact finite-sample distribution-free guarantees require \textsc{TriCal-LTT}.

Two modeling and evaluation choices also bound the current implementation. \textsc{TriCal} calibrates a static batch budget $M^*$ shared across queries rather than stopping early per query, and our experiments count LLM generations per query rather than measuring wall-clock serving latency. Combining batch semantic clustering with instance-adaptive stopping remains an open direction for future work. In addition, both \textsc{CLM} and \textsc{SAFER} are evaluated within the shared black-box similarity interface (\ref{app:clm} and \ref{app:safer}) because the cached \textsc{MiRD} generations do not store sequence token log-probabilities (for \textsc{SAFER}, this matches its black-box consistency-frequency instantiation in Appendix~E.3 of~\cite{wang2026safer}). Access to calibrated white-box token likelihoods could narrow part of their filtering gap.

\subsection{Conclusion}
We introduced \textsc{TriCal}, a unified two-dimensional calibration framework that brings the LLM sampling budget $M$ directly into clustered conformal calibration alongside a continuous cluster-support threshold $\tau$. By diagnosing fixed-$M{=}20$ tail-cluster inflation, asymmetric 2D loss monotonicity, and the mixed PAC--CRC composition gap in decoupled two-stage wrappers, \textsc{TriCal-CRC} and \textsc{TriCal-LTT} deliver empirical marginal and provable finite-sample PAC risk control under a single risk target $\alpha$ and a configurable compute-and-size objective. Across 8 open-weight LLMs and two English QA benchmarks under two automatic admissibility oracles, \textsc{TriCal} meets target set miscoverage while reducing generations per query by 55\%--90\%, avoiding both tail-cluster inflation and unclustered set bloat, and improving PAC deployment and co-deployed efficiency substantially over split-data sequential and two-stage baselines.

\section*{CRediT Authorship Contribution Statement}
\textbf{Zijun Jia:} Conceptualization, Methodology, Software, Validation, Formal analysis, Writing -- original draft.
\textbf{Yiyao Qian:} Methodology, Validation, Formal analysis, Writing -- review \& editing.
\textbf{Tianyi Zhou:} Software, Data curation, Investigation, Visualization.
\textbf{Diyin Tang:} Validation, Formal analysis, Writing -- review \& editing.
\textbf{Jinsong Yu:} Supervision, Resources, Project administration, Writing -- review \& editing.
\textbf{Zhiyuan Wang:} Conceptualization, Supervision, Methodology, Writing -- review \& editing.

\section*{Declaration of Competing Interest}
The authors declare that they have no known competing financial interests or personal relationships that could have appeared to influence the work reported in this paper.

\section*{Data Availability}
All experiments use publicly available open-ended QA benchmarks (\textsc{TriviaQA} and \textsc{CoQA}) and pre-cached model generations released by the \textsc{MiRD} benchmark~\cite{hu2026mird}. Calibration and evaluation code will be made publicly available upon acceptance.

\bibliographystyle{elsarticle-num}
\bibliography{custom}

\FloatBarrier
\appendix
\section{Theoretical Proofs and Implementation Details}
\label{app:proofs}

\subsection{Proof of Theorem~\ref{thm:crcc} (Track A Stability Control)}
\begin{proof}
Let $\mathcal{D}_{1:n+1} = (Z_1,\dots,Z_{n+1})$ be exchangeable and let $A_t$ be any permutation-invariant mapping from datasets to $\Lambda \cup \{\texttt{NO-DEPLOY}\}$, with $L_i(\texttt{NO-DEPLOY}) := 0$. By exchangeability of $\mathcal{D}_{1:n+1}$ and symmetry of $A_t$ and $A_t^*$, for every $i \in \{1,\dots,n+1\}$,
\begin{align*}
\E\big[L_{n+1}(A_t(\mathcal{D}_{1:n}))\big] &= \frac{1}{n+1}\sum_{i=1}^{n+1} \E\big[L_i(A_t(\mathcal{D}_{-i}))\big], \\
\E\big[L_{n+1}(A_t^*(\mathcal{D}_{1:n+1}))\big] &= \frac{1}{n+1}\sum_{i=1}^{n+1} \E\big[L_i(A_t^*(\mathcal{D}_{1:n+1}))\big].
\end{align*}
Subtracting the two identities yields
\[
\E\big[L_{n+1}(A_t(\mathcal{D}_{1:n}))\big] = \E\big[L_{n+1}(A_t^*(\mathcal{D}_{1:n+1}))\big] + \Delta(t).
\]
Since $A_t^*(\mathcal{D}_{1:n+1})$ selects a configuration satisfying $\frac{1}{n+1}\sum_{i=1}^{n+1} L_i(A_t^*(\mathcal{D}_{1:n+1})) \le t$ (or returns \texttt{NO-DEPLOY} with zero loss), taking expectations gives $\E[L_{n+1}(A_t^*(\mathcal{D}_{1:n+1}))] \le t$. Setting $t = \alpha - \Delta(t)$ therefore establishes $\E[L_{n+1}(A_t(\mathcal{D}_{1:n}))] \le \alpha$~\cite{angelopoulos2026nonmonotonic}. As emphasized in Section~\ref{sec:trical_crc}, replacing unknown $\Delta(t)$ by empirical bootstrap $\widehat{\Delta}_{\mathrm{boot}}$ evaluated at $\alpha$ yields a practical calibration rule rather than a finite-sample distribution-free guarantee.
\end{proof}

\subsection{Proof of Theorem~\ref{thm:ltt} (Track B Exact Bretz FWER and PAC Validity)}
\begin{proof}
Let $V = |\Lambda| = M_{\max} \cdot |\mathcal{T}|$. Our Uniform Bretz initialization sets $w^{(0)}_{(M_{\max},\tau_0)} = 1$ (and $0$ elsewhere), so $w^{(0)} \ge 0$ and $\sum_{u \in \Lambda} w^{(0)}_u = 1$. For the initial transition matrix $G^{(0)}$:
\begin{itemize}
    \item For $M \in \{2,\dots,M_{\max}\}$, row $(M,\tau_0)$ has two nonzero entries $1-g_v$ and $g_v$, summing to $1$.
    \item For $M \in \{2,\dots,M_{\max}\}$ and $1 \le j < T{-}1$, row $(M,\tau_j)$ has a single entry $1$ to $(M,\tau_{j+1})$; row $(M,\tau_{T-1})$ has a single entry $1$ to $(M{-}1,\tau_0)$.
    \item Row $(1,\tau_0)$ (and unused $M{=}1$ vertical nodes) has row sum $0 \le 1$, and all diagonal entries satisfy $G^{(0)}_{u,u} = 0$.
\end{itemize}
Hence $(w^{(0)}, G^{(0)})$ satisfies all structural requirements of Bretz et al.~\cite{bretz2009graphical}. By Theorem~1 of Bretz et al.~\cite{bretz2009graphical}, the iterative rejection and exact matrix-rewiring procedure in Algorithm~\ref{alg:bretz} is a consonant shortcut to the closed test induced by weighted Bonferroni intersection tests, guaranteeing (i) the rejected set $\widehat{\Lambda}_{\mathrm{safe}}$ is invariant to the order in which eligible nodes are rejected, and (ii) whenever all local $p$-values $p_u$ are super-uniform under $H_u: \mathcal{R}(u) > \alpha$ (without requiring independence across hypotheses $u \in \Lambda$),
\[
\Prob\Big(\exists\, u \in \widehat{\Lambda}_{\mathrm{safe}} : \mathcal{R}(u) > \alpha\Big) \;\le\; \delta.
\]
Finally, let $\widehat{\theta} \in \widehat{\Lambda}_{\mathrm{safe}} \cup \{\texttt{NO-DEPLOY}\}$ be chosen by minimizing empirical $J_\beta(M,\tau)$ over $\widehat{\Lambda}_{\mathrm{safe}}$ (or \texttt{NO-DEPLOY} if empty, with $\mathcal{R}(\texttt{NO-DEPLOY})=0 \le \alpha$). Then $\{\mathcal{R}(\widehat{\theta}) > \alpha\} \subseteq \{\exists\, u \in \widehat{\Lambda}_{\mathrm{safe}} : \mathcal{R}(u) > \alpha\}$, so $\Prob(\mathcal{R}(\widehat{\theta}) > \alpha) \le \delta$.
\end{proof}

\subsection{Story-Level WSR Martingale P-Values on CoQA}
\label{app:wsr}
On CoQA, turns within the same dialogue passage are statistically correlated. We therefore aggregate losses into independent story averages $X_g(M,\tau) \in [0, 1]$ across the $n{=}250$ i.i.d.\ calibration stories ($g{=}1,\dots,n$) processed in an independent random calibration order, and compute the predictable Waudby-Smith--Ramdas (WSR) betting supermartingale $p$-value~\cite{waudbysmith2024estimating} for $H_0: \E[X] \ge \alpha$:
\begin{equation}
\label{eq:wsr}
p_{\mathrm{WSR}}(X_{1:n}; \alpha) = \min\!\left(1,\, \exp\!\Big({-}\max_{1\le t \le n}\sum_{s=1}^{t} \log\big(1 + \lambda_s(\alpha - X_s)\big)\Big)\right),
\end{equation}
where
\[
\lambda_s = \min\!\left(\frac{0.75}{1-\alpha},\; \sqrt{\frac{2\log(2/0.05)}{n\,\widehat{\sigma}_{s-1}^2}}\right) \ge 0
\]
uses strictly predictable running variance $\widehat{\sigma}_{s-1}^2$ initialized at the $\alpha$-centered prior $(\hat{\mu}_0{=}\alpha,\, \hat{\sigma}_0^2{=}0.0625)$ and floored at $10^{-4}$. Since $X_s \in [0,1]$ implies $\alpha - X_s \ge -(1{-}\alpha)$, the cap $\lambda_s \le \frac{0.75}{1-\alpha}$ guarantees $1 + \lambda_s(\alpha - X_s) \ge 1 - 0.75 = 0.25 > 0$ for every possible outcome $X_s \in [0,1]$, so $\log(1+\lambda_s(\alpha - X_s))$ is always finite and well-defined. Moreover, because stories are i.i.d.\ in an independent random order and $\lambda_s$ is $\mathcal{F}_{s-1}$-measurable, under $H_0$ we have $\E[X_s \mid \mathcal{F}_{s-1}] = \E[X_s] \ge \alpha$, hence $\E[1 + \lambda_s(\alpha - X_s) \mid \mathcal{F}_{s-1}] \le 1$. Thus $\mathcal{M}_t = \prod_{s=1}^t (1 + \lambda_s(\alpha - X_s))$ is a strictly positive supermartingale with $\mathcal{M}_0{=}1$, and Ville's inequality yields exact finite-sample super-uniformity $\Prob(p_{\mathrm{WSR}} \le u) \le u$ for all $u \in [0,1]$.

\subsection{Exact Black-Box \textup{\textsc{CLM}} Baseline Specification}
\label{app:clm}
Because the pre-cached \textsc{MiRD} generations do not store sequence token log-probabilities, we instantiate \textsc{CLM}~\cite{quach2024conformal} in the same black-box similarity interface used by all methods:
\begin{enumerate}
    \item \textbf{Prefix similarity quality score:} For sequential candidate $G_k$ ($k \in \{1,\dots,20\}$), its quality score is its mean similarity to all candidates generated up to step $k$, $q(G_k) = \frac{1}{k}\sum_{j=1}^{k}\mathrm{sim}(G_k, G_j)$. For the first candidate ($k{=}1$), $q(G_1) = \mathrm{sim}(G_1, G_1) = 1.0$, so $G_1$ passes any quality filter $\lambda_2 \le 1$.
    \item \textbf{Sequential filtering and stopping grid:} Over the $6 \times 9 = 54$ configuration grid
    \begin{align*}
    \lambda_2 &\in \{0.0,\, 0.25,\, 0.40,\, 0.55,\, 0.70,\, 0.82\}, \\
    \lambda_3 &\in \{0.4,\, 0.8,\, 1.2,\, 1.8,\, 2.5,\, 3.5,\, 5.0,\, 8.0,\, 14.0\},
    \end{align*}
    at diversity threshold $0.60$, $G_k$ is appended to $\Cset$ if $q(G_k) \ge \lambda_2$ and $\max_{y \in \Cset}\mathrm{sim}(G_k, y) < 0.60$. Decoding stops at the earliest step $k \le 20$ where $\sum_{y \in \Cset} q(y) \ge \lambda_3$ (otherwise draws all $20$ candidates).
    \item \textbf{20/80 Pareto-sequence LTT calibration:} Each calibration set $\mathcal{D}_{\mathrm{cal}}$ is randomly split into 20\% tuning units ($\max(20, \mathrm{round}(0.20 n))$) and 80\% testing units. Configurations are ordered by empirical tuning risk (tie-broken by $J_\beta$) and pruned to the strictly decreasing-$J_\beta$ tuning Pareto sequence. The sequence is tested sequentially on the 80\% testing split at level $\delta{=}0.05$ using the \emph{exact same} finite-sample $p$-value as \textsc{TriCal-LTT} (lower-tail binomial on TriviaQA; story-level WSR martingale Eq.~\eqref{eq:wsr} on CoQA), halting at the first non-rejection and deploying the certified configuration with lowest tuning $J_\beta$ (or \texttt{NO-DEPLOY} if none passes).
\end{enumerate}

\subsection{Exact Black-Box \textup{\textsc{SAFER}} Specification and Composition Counterexample}
\label{app:safer}
Following Wang et al.~\cite{wang2026safer} (Eqs.~2--15 and black-box Appendix~E.3), we implement verbatim two-stage black-box \textsc{SAFER} over the exact same cached generations and similarity matrices ($M_{\max}{=}20$, $\delta{=}0.05$):
\begin{enumerate}
    \item \textbf{Risk-budget partition:} Given target risk $\alpha$, choose $(\alpha_1, \beta_f)$ satisfying $\alpha_1 + (1{-}\alpha_1)\beta_f = \alpha$: (a) \emph{balanced} $\alpha_1 = \beta_f = 1 - \sqrt{1{-}\alpha}$ (matching Table~1 of~\cite{wang2026safer}), and (b) \emph{sampling-heavy} $\alpha_1 = 0.80\alpha$, $\beta_f = (\alpha{-}\alpha_1)/(1{-}\alpha_1)$.
    \item \textbf{Stage~I (Abstention-aware sampling):} For each budget $s \in \{1,\dots,20\}$, evaluate raw unclustered sampling miss $m_i(s) = \Ind[\forall j \le s,\, A(x_i, G_j){=}0]$ and select $\hat{s} = \inf\{s \in [1,20] : p(s; \alpha_1) \le \delta\}$, where $p(s; \alpha_1)$ is the exact Clopper--Pearson lower-tail binomial $p$-value on TriviaQA (algebraically equivalent to $\widehat{R}^+(s) \le \alpha_1$ in Eq.~(4) of~\cite{wang2026safer}) and the story-level WSR martingale $p$-value Eq.~\eqref{eq:wsr} on CoQA. If no $s \le 20$ passes, output \texttt{NO-DEPLOY}.
    \item \textbf{Stage~II (Conformalized filtering):} Form the covered calibration subset $\mathcal{D}_{\mathrm{cal}}(\hat{s}) = \{i \in \mathcal{D}_{\mathrm{cal}} : m_i(\hat{s}){=}0\}$ of size $N'$. For every query and sample $j \in \{1,\dots,\hat{s}\}$, compute the strictly causal black-box consistency score from Appendix~E.3 of~\cite{wang2026safer} using \emph{only} the $\hat{s}$ drawn candidates: $U_{\hat{s}}(G_j) = 1 - \frac{1}{\hat{s}}\sum_{k=1}^{\hat{s}}\Ind[\mathrm{sim}(G_j, G_k) \ge 0.60]$. Calibrate $\hat{t} = \inf\{t : (N' L_{N'}(t) + 1)/(N' + 1) \le \beta_f\}$ via Eq.~(13) of~\cite{wang2026safer} (at story level on CoQA for exact exchangeability), and output the raw unclustered set $C_{\hat{t}}(x) = \{G_j : j \le \hat{s},\; U_{\hat{s}}(G_j) \le \hat{t}\}$.
\end{enumerate}

\paragraph{Counterexample to End-to-End PAC Composition (Eq.~\eqref{eq:safer_comp})}
Suppose Stage~I satisfies its PAC bound deterministically at the boundary, $r(\hat{s}) \equiv \alpha_1$ (so $\Prob_{\mathcal{D}_{\mathrm{cal}}}(r(\hat{s}) \le \alpha_1) = 1 \ge 1{-}\delta$), while Stage~II applies standard split CRC / conformal quantile calibration on $N'$ i.i.d.\ covered calibration points using a continuous nonconformity score (such as the sentence token entropy in Eq.~(11) of~\cite{wang2026safer}) with no ties. Let $k = \lfloor (N'{+}1)\beta_f \rfloor \ge 1$. By classical order-statistic theory~\cite{vovk2005algorithmic,angelopoulos2023conformal}, over i.i.d.\ draws of $\mathcal{D}_{\mathrm{cal}}(\hat{s})$ of size $N'$, the deployed Stage-II conditional filtering error rate $q(\hat{s}, \hat{t})$ is distributed exactly as $\mathrm{Beta}(k,\, N'{+}1{-}k)$, which satisfies the marginal CRC guarantee $\E_{\mathcal{D}_{\mathrm{cal}}}[q(\hat{s}, \hat{t})] = \frac{k}{N'+1} \le \beta_f$. Yet for $N'{=}999$ and $\beta_f{=}0.10$ ($k{=}100$), direct evaluation yields
\[
\Prob_{\mathcal{D}_{\mathrm{cal}}}\!\Big(R_{\mathrm{final}}(\hat{s}, \hat{t}) > \alpha_1 + (1{-}\alpha_1)\beta_f\Big) \;=\; \Prob\!\big(\mathrm{Beta}(100, 900) > 0.10\big) \;=\; 0.489 \;\gg\; \delta = 0.05,
\]
and as $N' \to \infty$ this exceedance probability converges to $1/2$ by the central limit theorem. (Even simpler, any two-point distribution $q \in \{\beta_f - \varepsilon, \beta_f + \varepsilon\}$ with equal probability $1/2$ satisfies $\E[q]{=}\beta_f$ while failing with probability $1/2$.) Moreover, sharing the same $\mathcal{D}_{\mathrm{cal}}$ across Stage~I and Stage~II makes $\hat{s}$ data-dependent, violating naive cross-stage independence. Thus, guaranteeing $\Prob_{\mathcal{D}_{\mathrm{cal}}}(R_{\mathrm{final}} > \alpha) \le \delta$ requires certifying the deployed 2D configuration jointly under a single high-probability bound, as in \textsc{TriCal-LTT} (Theorem~\ref{thm:ltt}).

\subsection{Exact Sparse Matrix Update Complexity}
Although $|\Lambda| = 320$, every node in $G^{(0)}$ has out-degree $\le 2$ and in-degree $\le 2$. Implementing Line~5 of Algorithm~\ref{alg:bretz} by updating only nonzero in-neighbors $\{v : G_{v,u} > 0\}$ and out-neighbors $\{v' : G_{u,v'} > 0\}$ is mathematically bit-for-bit identical to dense Bretz rewiring while running in under $1\text{ ms}$ per calibration split.

\FloatBarrier
\section{Per-Model Risk Diagnostics and Performance Breakdowns}
\label{app:per_model}
\setcounter{table}{0}

Tables~\ref{tab:app_tqa_sim}--\ref{tab:app_coqa_ent} present full per-model risk diagnostics and performance across all 8 open-weight LLMs on TriviaQA and all 6 open-weight LLMs on CoQA (200 splits each, $\beta{=}8$), explicitly separating full-pool sampling miss $R_{\mathrm{miss}}(20)$, clustered medoid risk $R_{20,\tau_0}$, native \textsc{MiRD} test risk, pointwise $0{\to}1$ flip rates at $\tau{=}0.50$, and per-model deployed-conditional risk (\textbf{CondR\%}) and empirical exceedance (\textbf{Viol\%}).

\begin{table}[!htbp]
\centering
\linespread{1.05}\selectfont
\caption{Per-model risk diagnostics and performance across all 8 LLMs on TriviaQA-Sim ($\alpha{=}10\%$, 200 splits, $\beta{=}8$). Flip\% is pointwise $0{\to}1$ non-monotonicity rate at $\tau{=}0.50$; $R_{\mathrm{miss}}$ and $R_{20,\tau_0}$ denote full-pool sampling miss and clustered medoid risk (\%) at $M{=}20$; MiRD and CondR report test miscoverage (\%).}
\label{tab:app_tqa_sim}
\setlength{\tabcolsep}{3.2pt}
\resizebox{\textwidth}{!}{%
\begin{tabular}{l cccc ccccc ccccc ccc}
\toprule
Model & \multicolumn{4}{c}{Risk Diagnostics ($M{=}20$)} & \multicolumn{5}{c}{\textsc{TriCal-CRC} (Track A)} & \multicolumn{5}{c}{\textsc{TriCal-LTT} (Track B)} & \multicolumn{3}{c}{\textsc{CLM} (Track B)} \\
\cmidrule(lr){2-5}\cmidrule(lr){6-10}\cmidrule(lr){11-15}\cmidrule(lr){16-18}
 & Flip\% & $R_{\mathrm{miss}}$ & $R_{20,\tau_0}$ & MiRD & Dep\% & CondR & Calls & Size & $J_8$ & Dep\% & CondR & Viol\% & Calls & $J_8$ & Dep\% & Calls & Size \\
\midrule
Llama-3.1-70B-Instruct & 1.1 & 1.5 & 2.2 & 3.9 & 100.0 & 5.2 & 1.0 & 1.00 & 9.0 & 100.0 & 5.2 & 0.0 & 1.0 & 9.0 & 100.0 & 1.0 & 1.00 \\
Llama-3.1-8B-Instruct & 2.3 & 2.4 & 4.2 & 8.4 & 100.0 & 9.8 & 2.2 & 1.11 & 11.2 & 100.0 & 8.5 & 0.0 & 2.9 & 12.4 & 100.0 & 15.5 & 1.31 \\
Qwen2.5-14B-Instruct & 3.5 & 2.1 & 5.0 & 6.8 & 100.0 & 9.6 & 1.4 & 1.02 & 9.6 & 100.0 & 8.8 & 0.0 & 2.2 & 10.5 & 100.0 & 17.5 & 1.15 \\
Qwen2.5-7B-Instruct & 5.1 & 2.8 & 7.0 & 9.6 & 100.0 & 9.9 & 4.6 & 1.17 & 14.0 & 100.0 & 9.0 & 0.0 & 6.0 & 15.8 & 56.5 & 19.3 & 1.41 \\
Qwen2.5-3B-Instruct & 6.2 & 3.4 & 7.8 & 9.6 & 100.0 & 9.8 & 8.1 & 1.58 & 20.8 & 100.0 & 9.0 & 0.0 & 10.9 & 24.9 & 0.5 & 19.8 & 2.11 \\
openchat\_3.5 & 2.1 & 3.3 & 5.3 & 9.2 & 100.0 & 9.6 & 2.0 & 1.07 & 10.6 & 100.0 & 8.7 & 0.0 & 2.6 & 11.5 & 100.0 & 16.6 & 1.23 \\
vicuna-13b-v1.5 & 1.8 & 3.3 & 5.3 & 9.1 & 100.0 & 9.6 & 3.0 & 1.15 & 12.2 & 100.0 & 8.8 & 0.0 & 3.5 & 13.3 & 100.0 & 15.7 & 1.40 \\
vicuna-7b-v1.5 & 2.9 & 4.5 & 7.3 & 9.6 & 100.0 & 10.0 & 6.6 & 1.50 & 18.6 & 100.0 & 9.1 & 0.0 & 8.5 & 21.5 & 98.5 & 19.2 & 1.87 \\
\bottomrule
\end{tabular}%
}
\end{table}

\begin{table}[!htbp]
\centering
\linespread{1.05}\selectfont
\caption{Per-model risk diagnostics and performance across all 8 LLMs on TriviaQA-Ent ($\alpha{=}25\%$, 200 splits, $\beta{=}8$). Models where clustered risk $R_{20,\tau_0} > 25\%$ (\texttt{Qwen2.5-7B/3B}, \texttt{Vicuna-7B}) cause \textsc{MiRD} to violate $\alpha$ (\textcolor{violred}{\textsuperscript{\dag}}), while both \textsc{TriCal} tracks cleanly abstain.}
\label{tab:app_tqa_ent}
\setlength{\tabcolsep}{3.2pt}
\resizebox{\textwidth}{!}{%
\begin{tabular}{l cccc ccccc ccccc ccc}
\toprule
Model & \multicolumn{4}{c}{Risk Diagnostics ($M{=}20$)} & \multicolumn{5}{c}{\textsc{TriCal-CRC} (Track A)} & \multicolumn{5}{c}{\textsc{TriCal-LTT} (Track B)} & \multicolumn{3}{c}{\textsc{CLM} (Track B)} \\
\cmidrule(lr){2-5}\cmidrule(lr){6-10}\cmidrule(lr){11-15}\cmidrule(lr){16-18}
 & Flip\% & $R_{\mathrm{miss}}$ & $R_{20,\tau_0}$ & MiRD & Dep\% & CondR & Calls & Size & $J_8$ & Dep\% & CondR & Viol\% & Calls & $J_8$ & Dep\% & Calls & Size \\
\midrule
Llama-3.1-70B-Instruct & 5.8 & 4.5 & 9.8 & 11.9 & 100.0 & 14.4 & 1.0 & 1.00 & 9.0 & 100.0 & 14.4 & 0.0 & 1.0 & 9.0 & 100.0 & 1.0 & 1.00 \\
Llama-3.1-8B-Instruct & 9.1 & 10.7 & 20.8 & 24.6 & 100.0 & 24.8 & 5.7 & 1.34 & 16.5 & 100.0 & 23.6 & 0.0 & 7.2 & 18.9 & 45.5 & 19.7 & 1.85 \\
Qwen2.5-14B-Instruct & 11.2 & 12.2 & 24.1 & 24.8 & 89.5 & 25.1 & 11.8 & 1.20 & 21.5 & 27.0 & 24.9 & 0.0 & 16.0 & 26.1 & 0.0 & -- & -- \\
Qwen2.5-7B-Instruct & 12.9 & 17.3 & 32.3 & \textcolor{violred}{32.3\textsuperscript{\dag}} & 0.0 & -- & -- & -- & -- & 0.0 & -- & 0.0 & -- & -- & 0.0 & -- & -- \\
Qwen2.5-3B-Instruct & 15.2 & 21.0 & 39.9 & \textcolor{violred}{39.9\textsuperscript{\dag}} & 0.0 & -- & -- & -- & -- & 0.0 & -- & 0.0 & -- & -- & 0.0 & -- & -- \\
openchat\_3.5 & 7.1 & 15.3 & 24.1 & 24.3 & 77.5 & 25.1 & 14.6 & 1.49 & 26.5 & 26.0 & 24.9 & 0.0 & 18.7 & 31.6 & 0.0 & -- & -- \\
vicuna-13b-v1.5 & 6.0 & 15.3 & 23.8 & 23.9 & 95.0 & 24.9 & 12.7 & 1.63 & 25.7 & 58.0 & 24.3 & 0.0 & 17.0 & 31.4 & 0.0 & -- & -- \\
vicuna-7b-v1.5 & 11.0 & 22.3 & 36.1 & \textcolor{violred}{36.1\textsuperscript{\dag}} & 0.0 & -- & -- & -- & -- & 0.0 & -- & 0.0 & -- & -- & 0.0 & -- & -- \\
\bottomrule
\end{tabular}%
}
\end{table}

\begin{table}[!htbp]
\centering
\linespread{1.05}\selectfont
\caption{Per-model risk diagnostics and performance across all 6 LLMs on CoQA-Sim ($\alpha{=}25\%$, 200 story-level splits across 500 independent stories, $\beta{=}8$). \textsc{MiRD} exceedance on \texttt{Qwen2.5-14B} reflects both irreducible $R_{\mathrm{miss}}(20){=}30.3\%$ and medoid drift ($R_{20,\tau_0}{=}44.8\%$), while \texttt{Qwen2.5-3B} crosses $\alpha$ via medoid drift ($24.9\% \to 41.9\%$).}
\label{tab:app_coqa_sim}
\setlength{\tabcolsep}{3.2pt}
\resizebox{\textwidth}{!}{%
\begin{tabular}{l cccc ccccc ccccc ccc}
\toprule
Model & \multicolumn{4}{c}{Risk Diagnostics ($M{=}20$)} & \multicolumn{5}{c}{\textsc{TriCal-CRC} (Track A)} & \multicolumn{5}{c}{\textsc{TriCal-LTT} (Track B)} & \multicolumn{3}{c}{\textsc{CLM} (Track B)} \\
\cmidrule(lr){2-5}\cmidrule(lr){6-10}\cmidrule(lr){11-15}\cmidrule(lr){16-18}
 & Flip\% & $R_{\mathrm{miss}}$ & $R_{20,\tau_0}$ & MiRD & Dep\% & CondR & Calls & Size & $J_8$ & Dep\% & CondR & Viol\% & Calls & $J_8$ & Dep\% & Calls & Size \\
\midrule
Llama-3.1-8B-Instruct & 7.8 & 13.0 & 18.2 & 24.5 & 100.0 & 24.5 & 3.2 & 1.23 & 13.0 & 100.0 & 22.6 & 0.0 & 4.6 & 15.9 & 100.0 & 15.3 & 1.49 \\
Qwen2.5-14B-Instruct & 12.4 & 30.3 & 44.8 & \textcolor{violred}{44.9\textsuperscript{\dag}} & 0.0 & -- & -- & -- & -- & 0.0 & -- & 0.0 & -- & -- & 0.0 & -- & -- \\
Qwen2.5-3B-Instruct & 15.8 & 24.9 & 41.9 & \textcolor{violred}{42.0\textsuperscript{\dag}} & 0.0 & -- & -- & -- & -- & 0.0 & -- & 0.0 & -- & -- & 0.0 & -- & -- \\
openchat\_3.5 & 6.2 & 13.1 & 16.2 & 24.0 & 100.0 & 24.4 & 2.7 & 1.16 & 11.9 & 100.0 & 22.0 & 0.0 & 3.1 & 13.6 & 100.0 & 13.4 & 1.45 \\
vicuna-13b-v1.5 & 8.5 & 16.5 & 20.5 & 23.8 & 100.0 & 24.6 & 7.0 & 2.52 & 27.2 & 100.0 & 22.7 & 0.0 & 9.3 & 34.3 & 89.5 & 18.7 & 4.26 \\
vicuna-7b-v1.5 & 8.3 & 15.5 & 21.6 & 24.1 & 100.0 & 24.6 & 7.7 & 1.70 & 21.3 & 100.0 & 22.9 & 0.5 & 11.3 & 26.7 & 77.5 & 19.1 & 2.10 \\
\bottomrule
\end{tabular}%
}
\end{table}

\begin{table}[!htbp]
\centering
\linespread{1.05}\selectfont
\caption{Per-model risk diagnostics and performance across all 6 LLMs on CoQA-Ent ($\alpha{=}25\%$, 200 story-level splits, $\beta{=}8$).}
\label{tab:app_coqa_ent}
\setlength{\tabcolsep}{3.2pt}
\resizebox{\textwidth}{!}{%
\begin{tabular}{l cccc ccccc ccccc ccc}
\toprule
Model & \multicolumn{4}{c}{Risk Diagnostics ($M{=}20$)} & \multicolumn{5}{c}{\textsc{TriCal-CRC} (Track A)} & \multicolumn{5}{c}{\textsc{TriCal-LTT} (Track B)} & \multicolumn{3}{c}{\textsc{CLM} (Track B)} \\
\cmidrule(lr){2-5}\cmidrule(lr){6-10}\cmidrule(lr){11-15}\cmidrule(lr){16-18}
 & Flip\% & $R_{\mathrm{miss}}$ & $R_{20,\tau_0}$ & MiRD & Dep\% & CondR & Calls & Size & $J_8$ & Dep\% & CondR & Viol\% & Calls & $J_8$ & Dep\% & Calls & Size \\
\midrule
Llama-3.1-8B-Instruct & 7.9 & 10.4 & 15.0 & 23.4 & 100.0 & 24.4 & 1.8 & 1.07 & 10.3 & 100.0 & 22.3 & 0.5 & 2.1 & 11.5 & 100.0 & 13.7 & 1.42 \\
Qwen2.5-14B-Instruct & 11.1 & 15.0 & 27.4 & \textcolor{violred}{27.4\textsuperscript{\dag}} & 0.0 & -- & -- & -- & -- & 0.0 & -- & 0.0 & -- & -- & 0.0 & -- & -- \\
Qwen2.5-3B-Instruct & 13.7 & 13.8 & 26.9 & \textcolor{violred}{26.9\textsuperscript{\dag}} & 0.5 & 29.5 & 17.0 & 2.06 & 33.5 & 0.0 & -- & 0.0 & -- & -- & 0.0 & -- & -- \\
openchat\_3.5 & 7.1 & 11.5 & 15.4 & 23.5 & 100.0 & 24.3 & 2.0 & 1.10 & 10.8 & 100.0 & 22.2 & 0.0 & 2.4 & 12.2 & 100.0 & 13.4 & 1.45 \\
vicuna-13b-v1.5 & 9.0 & 12.7 & 16.0 & 23.4 & 100.0 & 24.4 & 3.0 & 1.61 & 15.9 & 100.0 & 22.5 & 0.0 & 3.9 & 19.3 & 100.0 & 10.7 & 2.36 \\
vicuna-7b-v1.5 & 8.8 & 12.7 & 18.3 & 24.5 & 100.0 & 24.5 & 3.4 & 1.33 & 14.0 & 100.0 & 22.6 & 0.0 & 4.7 & 16.8 & 100.0 & 15.7 & 1.66 \\
\bottomrule
\end{tabular}%
}
\end{table}

\FloatBarrier

\end{document}